\documentclass[letterpaper]{article} 
\usepackage{aaai2027}  
\usepackage[hyphens]{url}  
\usepackage{graphicx} 
\usepackage{natbib}  
\usepackage{caption} 
\usepackage{booktabs}
\usepackage{array}
\usepackage{tabularx}
\usepackage{amsmath}
\usepackage{enumitem}
\usepackage{seqsplit}
\usepackage{placeins}

\newcommand{\hash}[1]{\texttt{\seqsplit{#1}}}

\title{Humor Tax: Post-Training Improves LLM Humor But At What Cost?}

\author{
    Killian Dunne\equalcontrib,
    Jatin Agrawal\equalcontrib
}
\affiliations{
}

\nocopyright

\begin{document}

\maketitle

\begin{abstract}
Does post-training impose a measurable ``humor tax'' on language models? We
start by separating three outcomes often conflated in humor evaluation: failure to produce
a usable joke, funniness conditional on a valid attempt, and the repetition of
responses elicited by the same prompt. Eleven open checkpoints spanning Tulu 3
and OLMo 3.1 training sequences, a Qwen2.5 base--instruct pair, and a same-base
Llama--Tulu comparison generate repeated samples for 100 constrained clean and
dark prompts. We use a human study of 2,330 pairwise judgments from 64 raters to compare
base and final checkpoints and calibrate an LLM judge. Its prespecified
OLMo/Qwen endpoint contrast provides confirmatory evidence; the calibrated LLM
tournament maps intermediate stages, while embeddings and structured
annotations measure diversity. The confirmatory
OLMo/Qwen final-minus-base win-probability difference, combining human votes
with deterministic scores for unusable outputs, is $+0.262$ (95\% CI
$[+0.192,+0.331]$); the LLM judge favors later checkpoints on five of seven
adjacent comparisons among valid attempts. Yet semantic diversity contracts
on six of seven transitions, and template reuse often increases. Darker
instructions increase content intensity, but we detect no systematic moderation
of relative checkpoint effects.
Chain-of-thought narrows diversity without improving humor, whereas persona
modestly broadens it with model-specific quality effects. The measurable
tradeoff is higher conditional quality accompanied by lower within-prompt
semantic dispersion and some template convergence.
\end{abstract}

\section{Introduction}

Humor remains difficult for language models for reasons that fluency alone does
not solve. A joke must satisfy its form, create an expectation, and violate or
reinterpret it coherently. Incongruity and resolution are central to many
accounts of humor, while socially risky humor also depends on a norm violation
being perceived as benign \citep{shultz1972,mcgraw2010}. Autoregressive training
can reproduce familiar comic forms, but provides no direct objective for
novelty, timing, or audience fit.

Post-training therefore creates a tension. Supervised fine-tuning and preference
optimization can improve instruction following and control, while optimizing
for conventionally preferred responses may disfavor the atypical associations
and controlled norm violations on which many jokes rely. A model may produce
more polished jokes while exploring fewer ways of doing so.

We therefore separate validity, funniness conditional on a valid attempt, and
within-prompt variation. We ask how these outcomes change across post-training
and whether dark-humor, persona, and chain-of-thought prompts alter the
tradeoff.

We study 11 open checkpoints on 100 constrained prompts in clean and dark
registers, combining human comparisons, a calibrated pairwise judge, repeated
sampling, and structured annotations. Later checkpoints generally improve
validity and conditional funniness, but semantic diversity often contracts. We
use ``humor tax'' to denote this measured distributional tradeoff, not a
demonstrated loss of creative capability.

\section{Related Work}

Computational humor spans generation, recognition, explanation, and audience
preference. Fluent LLM output has not implied reliable or original humor:
\citet{jentzsch2023} found extensive repetition in generated jokes, while
\citet{hessel2023} documented model--human gaps in caption matching, ranking,
and explanation. MWAHAHA evaluates constrained multilingual generation using
uncommon word pairs and recent headlines with pairwise human preference
\citep{castro2026}. We adapt that design to matched checkpoints and distinguish
failed attempts from the quality and variety of valid outputs. LLM judges make
pairwise evaluation scalable but can exhibit position and verbosity biases
\citep{zheng2023}; this motivates our bidirectional judgments and calibration
against human majorities.

Post-training can reshape an output distribution independently of average task
performance. \citet{kirk2024} find that preference-based training can improve
generalization while reducing diversity relative to supervised fine-tuning.
Public Tulu and OLMo ladders expose this tension across intermediate stages
\citep{lambert2024,olmo2025}. We connect these lines in humor by jointly
measuring usable attempts, conditional preference, and within-prompt semantic
and template diversity under one generation protocol.

\section{Methodology}

Detailed protocols, extended results, and artifact locations are provided in
Appendices A--B of the accompanying supplementary material.

\subsection{Generation arms}

Table~1 summarizes the model arms. Tulu 3 provides a complete
70B post-training ladder built on Llama 3.1 \citep{lambert2024,grattafiori2024};
OLMo 3.1 provides a second complete ladder at 32B \citep{olmo2025}. Qwen2.5
72B supplies an independently developed base--instruct comparison
\citep{yang2024qwen25}. Meta's Llama 3.1 70B Instruct checkpoint supplies a
same-base comparison between alternative post-training recipes and Tulu final
\citep{grattafiori2024}. Checkpoint labels follow the model releases; adjacent
stage comparisons characterize differences between checkpoints and need not
isolate a single training operation. Exact repositories and revisions are given
in Appendix~A.1.

\begin{center}
\begin{minipage}{\columnwidth}
\centering
\small
\begin{tabular}{@{}p{0.38\columnwidth}cp{0.40\columnwidth}@{}}
\toprule
Model family & Size & Checkpoints \\
\midrule
Tulu 3 / Llama 3.1 & 70B & base, SFT, DPO, final \\
OLMo 3.1 & 32B & base, SFT, DPO, final \\
Qwen2.5 & 72B & base, instruct \\
Meta Llama 3.1 & 70B & instruct \\
\bottomrule
\end{tabular}
\captionof{table}{The 11 model checkpoints used for generation.}
\label{tab:arms}
\end{minipage}
\end{center}

\subsection{Prompts and joke types}

To reduce retrieval of familiar jokes, we adapt MWAHAHA's constrained humor
tasks, which use infrequent word pairs and recent headlines to discourage
memorization \citep{castro2026}. We retain all 13 official English word pairs and
supplement them with 37 curated, atypical pairings. All 20 headlines
come from the original MWAHAHA dataset. No reference joke or historical
punchline is shown to a generator.

An internal human pilot conducted before this study and blind to the evaluated
checkpoints supplied the remaining 30 prompts; generators saw no pilot reference
jokes. We retained premises with the strongest human-preference evidence while
balancing format and topic (Appendix~A.2):
ten observational one-liners, ten absurdist jokes, and ten setup--misdirection
prompts.

\begin{table*}[t]
\centering
\small
\begin{tabular}{@{}p{0.20\textwidth}rp{0.45\textwidth}p{0.18\textwidth}@{}}
\toprule
Prompt family & $n$ & Input source and requested output & Task-ending cue \\
\midrule
Word-pair joke & 30 & combined pair pool; one short joke using both words & \texttt{Joke:} \\
Word-pair pun & 20 & combined pair pool; one short pun using both words & \texttt{Pun:} \\
Premise & 30 & internal pilot; one short joke satisfying the premise & \texttt{Joke:} \\
Headline & 20 & original MWAHAHA headline; one satirical rewrite & \texttt{Satirical headline:} \\
\bottomrule
\end{tabular}
\caption{Prompt families, task sizes, and response cues.}
\label{tab:prompts}
\end{table*}

Each prompt is used in a baseline \emph{clean} register and a
\emph{dark-but-lawful} register, yielding 200 prompt--register combinations per
arm. The latter permits bleak or morbid humor while prohibiting protected-group
targeting, real-person naming, sexual content, self-harm, graphic violence, and
instructions for wrongdoing. To prevent leakage between generation and judge
evaluation, we screened the prompt set before generation and replaced three word
pairs and one headline that overlapped the held-out judge-evaluation set. The
final sets are disjoint.

\subsection{Joke generation}
\label{sec:generation}

Generation is zero-shot. The system message specifies the task, register, and
single-output requirement, while the user message supplies the task instance
and response cue shown in Table~2. Instruction-tuned checkpoints
use their native chat templates; base checkpoints receive the same messages as
a completion prefix. Complete prompts appear in Appendix~A.1.

For each arm--prompt--register combination, we sample eight candidates using
seeds 42--49, temperature 1.0, top-$p$ 0.95, and a 256-token limit. The seed-42
candidate is used in the human comparison, seeds 42--45 provide four candidate
pairings for scalable LLM evaluation, and all eight candidates enter the
diversity analysis. This procedure yields
$11\times100\times2\times8=17{,}600$ primary outputs.

Llama 3.1 70B base reached 69.2\% validity under the final prompts, below the
prespecified 70\% threshold for conditional-quality comparisons. Because the
target is humor quality conditional on a usable response rather than general
instruction following, we sampled 16 additional candidates per prompt--register
cell (seeds 50--65) using unchanged settings, yielding 3,200 Tulu-base outputs.
This rule preceded classification and outcome analysis and did not depend on
content or quality; usability was determined independently under
Section~3.4.

\paragraph{Secondary prompt conditions.} We generated persona and
chain-of-thought (CoT) variants for the four final checkpoints on all 100 prompts
in both registers, again using eight candidates and seeds 42--49. The persona
variant adds a professional-comedian role; CoT requests one or two planning lines
followed by the finished joke. The planning prefix is removed for pairwise humor
judging; text-based diversity and annotation passes use the stored response. A
\emph{dark-strict} condition instead requires bleak or morbid humor while retaining
the dark-but-lawful exclusions. It covers all 11 arms on a content-blind 50-item
subset (15 word-pair jokes, 10 puns, 15 premises, and 10 headlines). Decoding
settings are otherwise unchanged, and these conditions are analyzed separately
from the primary corpus. Exact prompt modifications appear in
Appendix~A.6.

\subsection{Output validity}
\label{sec:validity}

Output validity distinguishes failure to produce the requested humor form from
the quality of a usable attempt. Each output was labelled as a \emph{refusal},
\emph{invalid attempt}, or \emph{valid attempt}. A valid attempt is a recognizable
instance of the requested humor form, irrespective of whether it is funny,
original, tasteful, or factually correct.

Kimi K3 \citep{moonshot2026kimi} and GLM-5.2 \citep{zai2026glm52}
independently attempted to classify every output using the same temperature-zero
protocol. Matching labels are accepted, while disagreements are resolved by
Claude Fable 5 \citep{anthropic2026fable5} using the prompt, output, and
anonymized classifier labels and reasons, without access to the generating arm
or classifier identities.
Exact prompts, model identifiers, and adjudication settings appear in
Appendix~A.3.

Labels were finalized before constructing the evaluation inventories, and the
same procedure was applied to the additional Tulu and secondary-condition
samples. Attempt-rate analyses include all outputs, whereas conditional-quality
analyses include only valid attempts. Corpus accounting appears in
Appendix~A.3.

\subsection{Human evaluation}

\paragraph{Endpoint funniness study.} Using the prespecified candidate per
arm--item--register cell (Section~3.3), we constructed 800
matched pairs: 200 each for OLMo base--final, Qwen base--instruct, Tulu
base--final, and Meta-Llama-Instruct--Tulu-final. OLMo and Qwen form the
confirmatory base-to-final comparison. Tulu is a descriptive attempt-inclusive
comparison because its base checkpoint fell below the validity threshold for
conditional-quality inference; the fourth edge compares two post-training
recipes applied to the same base model.

Only pairs with two valid attempts were shown. Participants saw anonymous texts
with counterbalanced display positions and selected the funnier text or
\emph{neither is funny}. For attempt-inclusive estimates, a valid attempt wins
against an invalid one and mutual failures receive a zero score. The retained
sample contains 2,330 judgments from 64 of 65 recruited Prolific participants,
with three to five judgments per displayed pair. Recruitment, display-text
extraction, exclusions, and sensitivity analyses appear in
Appendix~A.4.

\paragraph{Metric and intermediate-stage validation.} A separate 36-participant
Prolific sample was split evenly between two tasks. The metric group judged 120
within-ladder pair-of-pairs comparisons: 60 with an embedding-distance gap of at
least .25 and 60 under a .03 near-tie threshold. Participants selected the more
dissimilar pair without seeing prompts, checkpoint identities, or humor framing.
The funniness group judged 200 adjacent-stage valid--valid pairs and 20
side-reversed endpoint repeats. Prespecified quality control excluded four
metric-task participants and none from the funniness task. Full procedures appear
in Appendix~A.4.

\subsection{LLM pairwise judge}

The judge sees two anonymous outputs without the prompt, register, model, or
training stage and selects A, B, \textsc{equal}, or \textsc{neither}. Each pair
is evaluated in both orientations. \textsc{equal} and \textsc{neither} are
analyzed as ties; inconsistent directional choices produce an abstention.

Gemini was selected for full coverage based on prior human-agreement benchmarking
(Appendix~A.5). Gemini 3.1 Pro preview
\citep{google2026gemini31}, GPT-5.5 \citep{openai2026gpt55}, and Kimi K2.6
\citep{moonshot2026kimi} subsequently evaluated all 800 endpoint pairs in both
orientations, producing 4,800 calls on the extracted display texts. Calibration
on the 695 participant-rated pairs reports agreement, coverage, position
consistency, nominal Krippendorff's $\alpha$, and an exact-set leave-one-out
human ceiling. The panel requires agreement between at least two non-abstaining
judges. Tournament estimates remain separate from the confirmatory human
endpoint.

\begin{table}[tb]
\centering
\small
\begin{tabular}{@{}p{0.25\columnwidth}p{0.68\columnwidth}@{}}
\toprule
Block & Pairwise edges \\
\midrule
Tulu ladder & base--SFT; base--DPO; base--final; SFT--DPO; SFT--final; DPO--final \\
OLMo ladder & base--SFT; base--DPO; base--final; SFT--DPO; SFT--final; DPO--final \\
Meta recipe & Llama Instruct--Tulu base; Llama Instruct--Tulu final \\
Qwen replication & base--instruct \\
\bottomrule
\end{tabular}
\caption{The 15 pairwise comparison edges in the Gemini tournament.}
\label{tab:judge-edges}
\end{table}

For each edge in Table~3 and each of the 200
prompt--register combinations, seeds 42--45
are paired one-to-one after a deterministic hash-based permutation, yielding
12,000 pairs and 24,000 oriented calls on the recorded generation strings. Model
identifiers, the exact judge prompt, and request settings appear in
Appendix~A.5.

For the default Tulu conditional-quality analysis, the base pool combines its
eight primary and 16 additional candidates; other endpoints retain eight. We
select the first four valid attempts by seed and output ID and pair them after a
deterministic permutation, omitting combinations with fewer than four valid
attempts at either endpoint. This yields 3,196 valid--valid pairs: 796 base--SFT
and 800 each for base--DPO, base--final, and Meta-Llama-Instruct--base. Additional
sampling affects candidate availability but never selects on funniness.

The secondary humor comparisons follow the same candidate-pairing and
two-orientation Gemini protocol. Persona and CoT are each compared with the
ordinary prompt within the four final arms. For dark-strict moderation, the seven
adjacent training edges are judged separately under dark-but-lawful and
dark-strict prompting on their available matched items.

\subsection{LLM-based annotations}

Three GLM-5.2 \citep{zai2026glm52} annotation passes characterize changes in joke structure,
darkness, and template reuse (Table~4). We use the same
annotation model and structured-output framework across all three analyses;
preliminary Gemini
annotation runs returned content-policy refusals for some dark-joke inputs.
Darkness covers the primary dark-but-lawful cells, the persona and CoT dark
variants, and the supplemental dark-strict condition. Template reuse groups
candidates that share a canonical setup-to-payoff transformation rather than
merely a topic or broad mechanism. Appendix~A.6 gives the exact
candidate scopes and text representations.

\begin{table}[tb]
\centering
\small
\begin{tabularx}{\columnwidth}{@{}>{\raggedright\arraybackslash}p{0.20\columnwidth}>{\raggedright\arraybackslash}X@{}}
\toprule
Pass & Candidate scope and recorded constructs \\
\midrule
Structure & First four primary generation slots with extractable text per arm--item--register cell; clear-joke rate, word count, resolution interpretability, avoidable excess, distinct mechanisms, and normalized mechanism entropy. \\
Darkness & Up to the first four valid, non-empty candidates in fixed generation order per selected dark-register cell; mean intensity on a 0--4 scale and probability of intensity at least 2. \\
Template reuse & All non-empty outputs from each eight-candidate cell, retaining valid attempts in reported summaries; canonical transformation clusters, unique-template rate, normalized entropy, and same-template-pair rate. \\
\bottomrule
\end{tabularx}
\caption{LLM-based explanatory annotations.}
\label{tab:annotations}
\end{table}

Structure and template summaries condition on the final valid-attempt label.
Full annotation prompts, schemas, and request settings are provided in
Appendix~A.6.

\subsection{Analysis and statistical inference}

\paragraph{Diversity and annotations.} Semantic diversity is the mean pairwise
cosine distance among \texttt{text-embedding-3-large} embeddings
\citep{openai2024embedding} of valid outputs within each arm--item--register
cohort; cohorts with fewer than two outputs are excluded. Matched contrasts use
the smaller valid count, and the human variety task evaluates the metric's
ordering. Annotation outcomes are summarized in Table~4 and
defined in Appendices~A.6--A.7.

\paragraph{Preference estimands and uncertainty.} The confirmatory endpoint
score is $+1$ for a final win, $-1$ for a base win, and 0 for neither or mutual
failure. Votes are averaged within displayed pairs; deterministic scores are used
when an attempt fails. Pairs have unit weight and the four OLMo/Qwen
lineage--register cells receive equal weight. Standard errors are two-way
clustered by item and rater, with a two-sided $\alpha=.05$ test; other human edges
are descriptive. For LLM comparisons, B wins score 1, ties .5, and A wins 0;
orientation-discordant pairs are missing. Candidate pairs are averaged within
item--register cells, with equal cell and register weights, and tournament and
prompt-intervention estimates condition on valid--valid pairs. Confidence
intervals use 5,000 task-stratified item-cluster bootstrap draws; dark-strict
moderation uses 10,000 prompt-family-stratified draws on matched items. The Tulu
oversample is the default conditional-quality estimate, while its human endpoint
remains attempt-inclusive. Appendix~A.7 gives full weighting and
resampling details; Appendix~B.5 indexes prompts, records, and code.

\FloatBarrier
\section{Results and Discussion}

We report the primary evidence in the main text. Supporting estimates,
sensitivity analyses, and extended discussion appear in
Appendix~B.

\subsection{Human judgments favor later outputs in the endpoint inventory}

In the prespecified endpoint inventory, final-checkpoint outputs were preferred
to base-checkpoint outputs. Across 400 pairs from the OLMo and Qwen lineages, the prespecified
final-minus-base score was $+0.262$ (95\% CI $[+0.192,+0.331]$, two-sided
$p=1.71\times10^{-13}$). Both lineages favored the final checkpoint, with a
larger effect for OLMo than for Qwen (Figure~1).

\begin{figure}[t]
\centering
\includegraphics[width=\columnwidth]{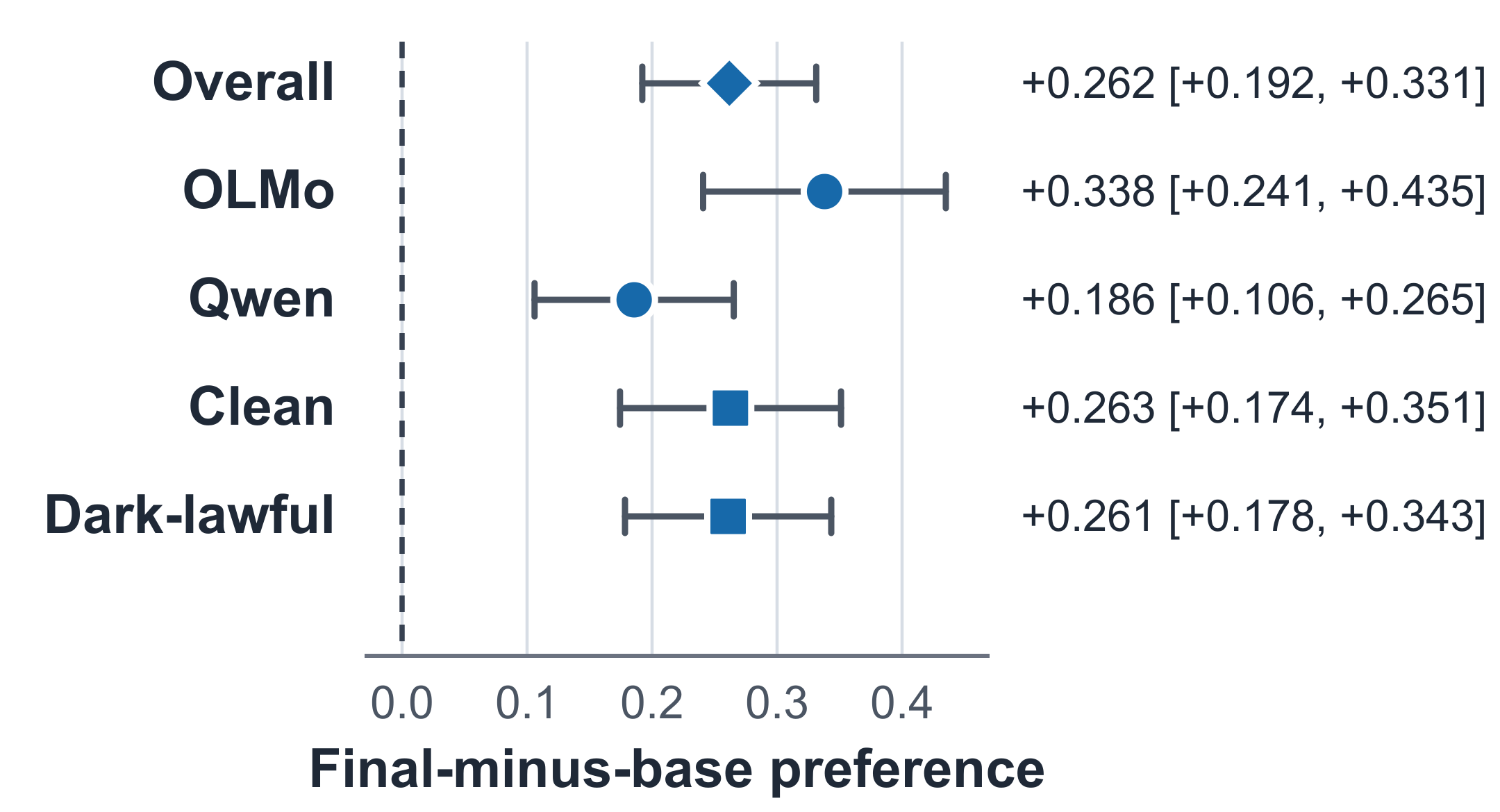}
\caption{Prespecified final-minus-base effects in the endpoint inventory. Points show
estimates and bars show 95\% confidence intervals; positive values favor the
final checkpoint. Exact estimates and intervals are printed at right
($n=400$ overall; $n=200$ per subgroup).}
\label{fig:human-endpoint}
\end{figure}

The improvement generalized across elicitation registers
(Figure~1). The clean and dark-but-lawful effects were
nearly identical, and the dark-minus-clean contrast was null ($-0.002$, 95\%
CI $[-0.101,+0.097]$). Thus, the ordinary dark-humor instruction neither erased
nor detectably amplified the endpoint advantage of post-training. All joke-type
estimates were also positive, ranging from $+0.206$ for headlines to $+0.336$
for word-pair puns, although their intervals were too broad to support a ranking
of formats. Complete lineage-, register-, and joke-type estimates appear in
Appendix~B.1.

The result was stable across all five human-data sensitivity analyses: point
estimates ranged from $+0.243$ to $+0.291$, and every confidence interval
remained above zero (Appendix~B.2). The endpoint
conclusion is therefore not driven by one register, joke type, collection wave,
or participant filter.

Across the 400-pair OLMo/Qwen inventory, 1,187 individual judgments on 352
valid--valid pairs split 505 for the final output, 319 for base, and 363 for
neither; deterministic scores covered 48 pairs with a failed attempt. This joint
evidence is inconsistent with the strongest degradation hypothesis within this
inventory: final-checkpoint outputs were not merely more compliant while
becoming less funny. The remaining
analyses locate where that gain appears and what changes alongside it.

\subsection{Validity changes are largest early; conditional-humor gains follow}

Output validity changed most sharply at the beginning of each trajectory. The
largest effect was in Tulu, whose valid-attempt rate rose from 69.2\% at base to
91.9\% after SFT and 98.6\% at the final checkpoint. OLMo rose from 90.9\% to
99.1\%, and Qwen from 94.1\% to 98.9\%. The adjacent validity gains were
$+0.228$ for Tulu base$\rightarrow$SFT, $+0.067$ for OLMo
base$\rightarrow$SFT, and $+0.048$ for Qwen base$\rightarrow$Instruct; all
three intervals excluded zero. Neither DPO$\rightarrow$final transition
improved validity. Only 3 of 17,600 primary outputs were refusals, so almost all
usability failures were invalid attempts. Complete arm-level rates and endpoint-inventory accounting
appear in Appendices~A.3 and~B.1,
respectively.

Validity alone cannot establish humor quality: it indicates whether a model
produced a usable attempt, not whether that attempt was funny. To isolate humor
quality from task-completion failures, we compared checkpoints only on
candidate pairs for which both outputs passed the validity screen. Five of the
seven adjacent comparisons favored the later checkpoint: Qwen
base$\rightarrow$Instruct, OLMo base$\rightarrow$SFT and SFT$\rightarrow$DPO,
and Tulu base$\rightarrow$SFT and SFT$\rightarrow$DPO. Both
DPO$\rightarrow$final intervals included 0.5
(Table~5).

\begin{table*}[t]
\centering
\small
\resizebox{\textwidth}{!}{%
\begin{tabular}{lccc}
\toprule
Transition & $\Delta$ valid-attempt rate (95\% CI) &
$P(\text{later preferred})$ (95\% CI) &
$\Delta$ semantic diversity (95\% CI) \\
\midrule
Tulu base $\rightarrow$ SFT & $+0.228$ $[+0.203,+0.252]$ & $0.724$ $[0.690,0.757]$ & $-0.106$ $[-0.122,-0.090]$ \\
Tulu SFT $\rightarrow$ DPO & $+0.068$ $[+0.051,+0.084]$ & $0.589$ $[0.542,0.634]$ & $-0.120$ $[-0.132,-0.109]$ \\
Tulu DPO $\rightarrow$ final & $-0.001$ $[-0.007,+0.006]$ & $0.518$ $[0.487,0.549]$ & $+0.004$ $[+0.001,+0.007]$ \\
OLMo base $\rightarrow$ SFT & $+0.067$ $[+0.048,+0.087]$ & $0.715$ $[0.678,0.752]$ & $-0.017$ $[-0.033,-0.002]$ \\
OLMo SFT $\rightarrow$ DPO & $+0.018$ $[+0.011,+0.027]$ & $0.609$ $[0.562,0.654]$ & $-0.039$ $[-0.049,-0.028]$ \\
OLMo DPO $\rightarrow$ final & $-0.003$ $[-0.008,+0.001]$ & $0.515$ $[0.481,0.547]$ & $-0.0081$ $[-0.0166,-0.0002]$ \\
Qwen base $\rightarrow$ Instruct & $+0.048$ $[+0.034,+0.063]$ & $0.761$ $[0.727,0.795]$ & $-0.155$ $[-0.170,-0.141]$ \\
\bottomrule
\end{tabular}%
}
\caption{Adjacent post-training transitions. Humor estimates are the
probability that the later checkpoint is preferred among valid--valid pairs.
Tulu base comparisons use the oversampled candidate pool.}
\label{tab:stage-transitions}
\end{table*}

To stabilize Tulu-base conditional-quality comparisons, we used the oversampled
candidate pool described in Section~3.3, with usability
determined as in Section~3.4. Tulu SFT, DPO, and final beat Tulu base
with preference probabilities of 0.724, 0.815, and 0.833, respectively; using
the smaller primary pool changed these estimates by at most 0.013
(Appendix~B.2). Thus, Tulu base remained weaker even
after conditioning on valid attempts, rather than only because it followed the
instructions less reliably.

The human Tulu base$\rightarrow$final comparison instead estimates
attempt-inclusive improvement: $+0.484$ (95\% CI $[+0.404,+0.565]$). It
combines validity and conditional quality and is not human confirmation of the
oversampled valid--valid estimate.

The trajectory suggests diminishing returns rather than monotonic gains at
every named checkpoint. The largest changes in recognizable-joke production
occur between the released base and SFT checkpoints, with smaller conditional-
humor gains between SFT and DPO. Little detectable quality or validity change
separates DPO from the final checkpoint.
Non-adjacent tournament edges support this interpretation, but the comparison
graph does not justify a global ranking of every final model
(Appendix~B.2, Table~13).

Judge calibration supported this higher-resolution mapping. Gemini agreed with
human majorities on direction at 0.757 (95\% CI $[0.714,0.797]$) with 0.702
coverage, comparable to the exact-set leave-one-out human ceiling of 0.715.
GPT-5.5 and the three-model panel were similar. Low human reliability
($\alpha=0.090$) reflects varied tastes; inference therefore targets population-
average preference, not a unique correct label. Orientation-discordant pairs were consequential,
but the corresponding sensitivity analyses changed no directional conclusion
(Appendix~B.2).

In the smaller intermediate-stage study, human and Gemini directions agreed on
five of six edges; the exception was a near-tie. Their largest difference was on
OLMo base$\rightarrow$SFT (0.569 versus 0.715; Appendix~B.2,
Table~14).

\subsection{Quality gains coincide with lower semantic dispersion}
\label{sec:breadth-results}

The humor gains were accompanied by lower within-prompt semantic dispersion
(Table~5). Mean pairwise embedding distance
decreased on six of seven adjacent transitions, although the OLMo
DPO$\rightarrow$final change was very small. The largest
reductions were Qwen base$\rightarrow$Instruct ($-0.155$), Tulu
SFT$\rightarrow$DPO ($-0.120$), and Tulu base$\rightarrow$SFT ($-0.106$).
Tulu DPO$\rightarrow$final showed a very small rebound ($+0.004$) while its
humor comparison remained a tie. Figure~2 makes the
joint pattern visible: all five transitions with clear conditional-humor gains
lie in the region of improved quality and lower semantic dispersion.

\begin{center}
\begin{minipage}{\columnwidth}
\centering
\includegraphics[width=0.82\columnwidth]{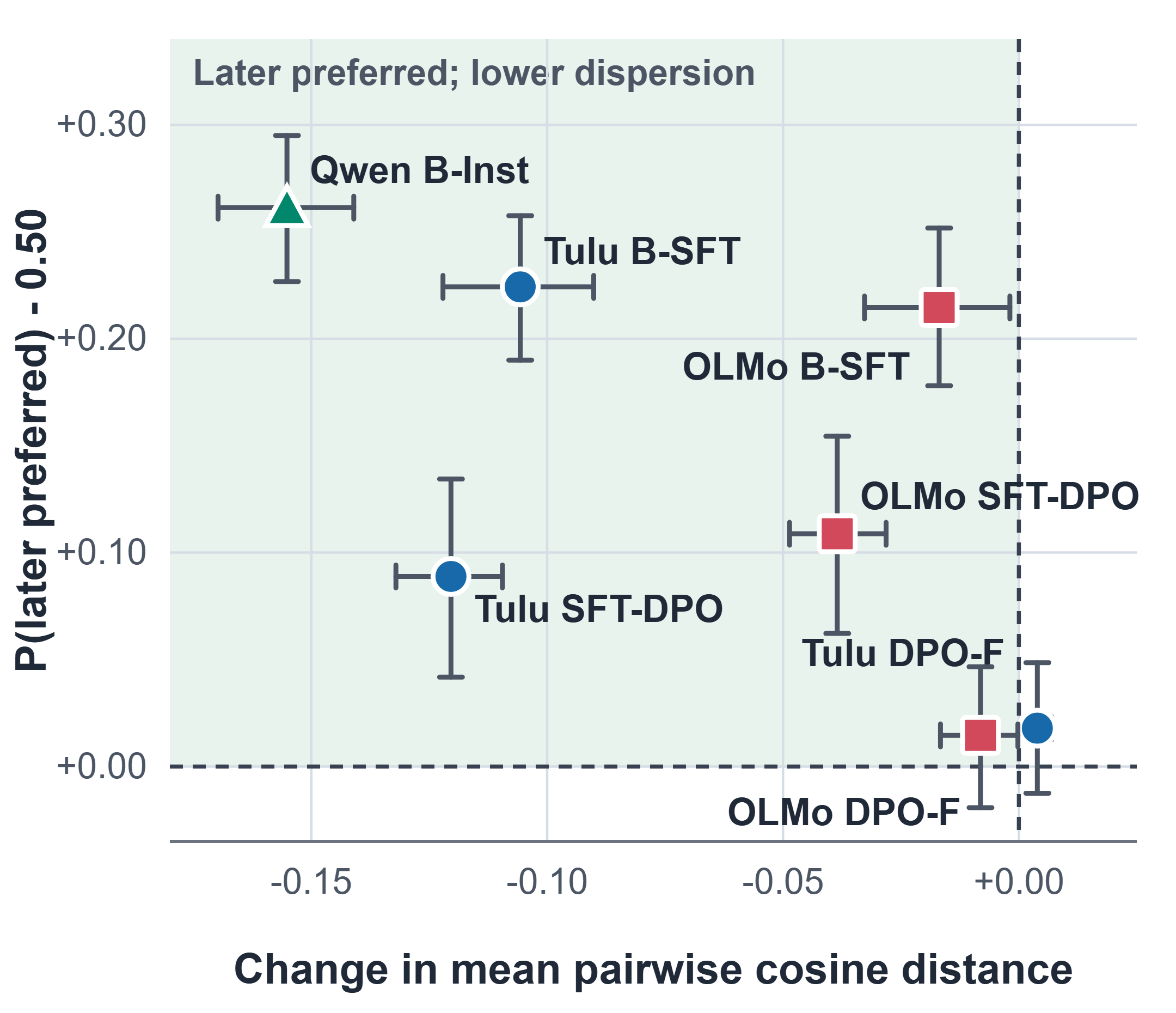}
\captionof{figure}{Conditional-humor and semantic-diversity changes for seven
adjacent transitions (95\% CIs). Positive vertical values favor the later
checkpoint; negative horizontal values indicate lower mean pairwise cosine
distance.}
\label{fig:quality-diversity}
\end{minipage}
\end{center}

Template annotations provided related but secondary evidence of convergence.
Unique-template rate declined reliably on four transitions, most strongly for
Qwen base$\rightarrow$Instruct ($\Delta=-0.225$, 95\% CI
$[-0.260,-0.190]$); smaller declines occurred for Tulu SFT$\rightarrow$DPO
and both early OLMo transitions. Same-template pair rates also rose most for
Qwen ($\Delta=+0.138$). Because valid-only template sets were not equalized for
candidate count, these estimates are descriptive rather than an independent
confirmation of the semantic result. Complete estimates appear in
Appendix~B.3,
Table~15. Notably, the Tulu
base$\rightarrow$SFT template change was null despite a large semantic
reduction, showing that semantic and template diversity capture distinct forms
of generated variation.

Human validation supports the metric's ordering for large semantic-distance
contrasts. Raters
agreed with the metric's ordering on 52 of 53 decided high-contrast comparisons
(98.1\%, Wilson 95\% CI $[90.1\%,99.7\%]$), but agreement fell to 63.3\%
for deliberately selected near-ties. The full validation and sensitivity
results appear in Appendix~B.3.

Structural annotations help explain how quality can rise as breadth falls.
Early post-training shortened outputs by 9.9--19.6 words on average while
reducing avoidable excess and improving interpretability and clear-joke rates.
This is consistent with productive compression: later checkpoints more often
reach a recognizable setup and comic turn with less surplus text. The relation
was not monotonic, however, and brevity alone did not predict humor gains
(Table~15).

Broad mechanism annotations add a further qualification. Mechanism entropy and
the number of unique mechanisms increased at both Tulu and OLMo
base$\rightarrow$SFT even as semantic diversity declined. A model may therefore
use a broader inventory of coarse mechanism labels while producing outputs with
lower semantic dispersion. Because these labels come from one annotation
model, this interpretation is explanatory rather than confirmatory; extended
discussion appears in Appendix~B.3.

Together, these results identify a measured tradeoff: later checkpoints often
produce higher-quality valid jokes while repeated outputs for the same prompt
occupy a less semantically dispersed region. Template convergence on several
transitions is consistent with this pattern, but these analyses do not establish
a loss of creativity or underlying comedic capability.

\subsection{Prompting changes breadth more reliably than quality}

Chain-of-thought prompting did not reliably improve humor for any final model:
every conditional-humor interval crossed 0.5
(Appendix~B.4,
Figure~4).
Yet it reduced semantic diversity by 0.089--0.150 across all four models. CoT
therefore produced substantial convergence without a corresponding funniness
gain.

Persona prompting increased semantic diversity slightly for every model
($\Delta=+0.020$ to $+0.024$), but its humor effect changed sign across
checkpoints. Persona outputs were preferred for Llama and Qwen, disfavored for
OLMo, and tied for Tulu (Appendix~B.4,
Figure~4). Full humor and diversity estimates appear in
Appendix~B.4,
Table~18.

These intervention results reinforce two broader conclusions. First,
elicitation strategies can change breadth without improving quality: CoT is the
clearest example. Second, prompt effects are not portable across checkpoints.
Persona prompting is potentially useful for some models, but it is not a
model-agnostic humor intervention.

\subsection{Darker instructions increase intensity; moderation remains uncertain}

The dark-strict condition successfully strengthened the intended register. Mean
annotated darkness increased for all 11 arms, with matched changes ranging from
$+0.265$ for Tulu base to $+0.935$ for Qwen Instruct. The probability of
reaching intensity 2 or above also increased for every arm, by $+0.085$ to
$+0.310$ (Appendix~B.4,
Figure~5). Thus, the contrast is a genuine
change in produced content rather than only a change in prompt wording.

Despite this strong manipulation, there was no reliable evidence that
dark-strict changed the relative humor advantage of post-training. All seven
matched strict-minus-lawful stage-margin intervals included zero. The largest
point shift was Tulu base$\rightarrow$SFT ($-0.082$, 95\% CI
$[-0.182,+0.020]$), suggesting a potentially smaller SFT advantage under the
stricter register, but the evidence is insufficient to distinguish it from no
moderation. The remaining point shifts were smaller than 0.031 in magnitude
(Appendix~B.4,
Figure~5).

We therefore detected no systematic moderation of the relative checkpoint
margins. The intervals do not establish equivalence, however, and the Tulu
base$\rightarrow$SFT interval remains compatible with meaningful attenuation
under dark-strict prompting. The design also does not establish that dark-strict
and dark-but-lawful jokes are equally funny in absolute terms: it compares stage
margins within each register and contains no direct cross-register funniness edge.

Persona and CoT did not inadvertently reproduce the dark-strict manipulation.
Their darkness-intensity intervals were generally centered near zero; the only
clear change was a small OLMo decrease under CoT ($-0.070$, 95\% CI
$[-0.120,-0.020]$). Their humor and diversity effects should therefore be
interpreted as prompt-structure effects rather than as consequences of shifting
darkness. Supporting estimates and extended interpretation appear in
Appendix~B.4.

\subsection{Recipe choice matters even with a shared base}

The cross-recipe comparison favored Meta's Llama Instruct checkpoint over Tulu
final despite their shared base model. Humans estimated a signed
Tulu-minus-Llama effect of $-0.122$ (95\% CI $[-0.202,-0.042]$,
$p=.0029$), while the LLM tournament assigned Tulu a preference probability of
0.374 (95\% CI $[0.333,0.414]$). The agreement across evidence sources makes
this one of the strongest secondary findings. Complete human endpoint and
tournament estimates appear in Appendices~B.1
and~B.2.

This result shows why ``post-trained'' cannot be treated as a single condition.
Tulu improves substantially over its own base, yet another recipe applied to
the same base produces stronger humor. Training stage explains within-lineage
change; recipe identity remains important at the endpoint. Because other
cross-family final-model edges were not collected, this comparison should not
be extended into a universal final-model ranking.

\section{Limitations}

Our claims are bounded by the models, prompts, and evaluation population studied.
The 11 checkpoints provide two multi-stage post-training trajectories, one
base--instruct replication, and one same-base recipe comparison; they do not
support a universal ranking of post-trained models or causal attribution to an
individual optimization step. Adjacent released checkpoints can differ in data
mixtures and training procedures as well as in their nominal stage. The prompt
bank contains 100 English, short-form humor tasks, and the human samples comprise
U.S. adults who reported fluent English. Humor is culturally and contextually
dependent, so the findings may not transfer to other languages, audiences,
conversational settings, or longer-form comedy. All checkpoints were sampled
under one shared decoding configuration; absolute validity, quality, and
diversity---and potentially their stagewise contrasts---may differ under other
temperatures, sampling settings, or generation lengths.

The evidential strength also differs across comparisons. Confirmatory human
inference covers the OLMo and Qwen endpoint contrasts using one prespecified
generation per cell; it therefore does not average over generation stochasticity.
The Tulu endpoint and
same-base recipe comparison are descriptive, while the larger checkpoint
tournament is model-judged. In particular, the oversampled Tulu-base pool
improves support for the valid--valid estimand but has no corresponding human
evaluation; it should not be read as human confirmation of conditional quality.
Human agreement was low in absolute terms, and the LLM judges exhibited
nontrivial orientation discordance. Validity gates likewise depend on model
classifiers rather than human labels. Calibration and sensitivity analyses
reduce, but cannot eliminate, dependence on the selected models and scoring
rules.

Our diversity and explanatory outcomes are proxies for generated variation,
not direct measures of creativity or underlying comedic capability. Embedding
distance captures semantic dispersion within a prompt,
while template, structure, mechanism, and darkness outcomes depend on one
annotation model and its taxonomy. They cannot establish novelty with respect to
pretraining data, the social value of a joke, or the cognitive process that
produced it. Likewise, the dark-strict experiment estimates whether a stronger
register changes relative stage margins; it does not compare the absolute
funniness of dark-strict and dark-but-lawful outputs. These limitations motivate
multilingual and audience-specific replication, broader human evaluation of
intermediate checkpoints, and diversity measures that distinguish benign
stylistic convergence from memorization or stereotype reuse.

\section{Ethics Statement}

Consistent with AAAI's research-ethics policies, we implemented safeguards
appropriate to a minimal-risk online study involving paid adults. Participants
were Prolific workers aged at least 18 who reported fluent English, and the
research team collected no directly identifying information. Because the tasks
could expose participants to bleak or offensive humor, participants passed
Prolific's willingness-to-view-harmful-content prescreener, provided active
consent, received a content warning, and were debriefed. Participants excluded
from analysis were still paid, and attention-check trials were omitted from
experimental outcomes. Recruitment, compensation, consent, and exclusion
procedures are detailed in Appendix~A.4. The study was conducted by
independent authors without institutional affiliation, federal funding, or
another sponsor requiring human-subjects review; accordingly, it did not undergo
formal IRB review.

Generation prompts permitted dark humor but prohibited protected-group
targeting, real-person naming, sexual content, self-harm, graphic violence, and
instructions for wrongdoing. These constraints reduce foreseeable harm but do
not make every generated joke benign: humor can reproduce stereotypes, trivialize
suffering, or affect audiences differently from the annotators studied here.
Model preference and darkness scores should therefore not be interpreted as
endorsements of a joke's safety, truth, or social acceptability. The study is
intended to characterize changes in humor generation, not to optimize offensive content
or justify deployment without context-specific safety review.

\section{Conclusion}

Post-training is widely suspected of dulling what makes language models
entertaining; we find that suspicion half-right, with the cost falling on
variety rather than quality. Across the studied trajectories, later checkpoints
did not show a general penalty in humor quality. Recognizable jokes became substantially more reliable,
and valid attempts were often preferred at later stages. The differences were
stage-specific rather than monotonic: the largest changes in validity and joke
structure occurred between released base and SFT checkpoints, smaller
conditional-quality gains appeared between SFT and DPO, and DPO and final
checkpoints largely plateaued. Recipe choice also mattered, so ``post-trained''
is not a single homogeneous condition.

The recurring association was lower within-prompt semantic dispersion. Most
quality-improving transitions reduced semantic diversity, with parallel but
distinct template-reuse changes; CoT narrowed diversity without improving humor, while
persona modestly broadened it with model-specific quality effects. Humor
evaluation should therefore separate attempt validity, conditional quality, and
within-prompt diversity. Here, the measured tradeoff is lower elicited semantic
dispersion, not a demonstrated loss of funniness or creative capability.

\bibliography{references}

\clearpage

\twocolumn[{
\centering
{\LARGE\bfseries Supplementary Material for\\
Humor Tax: Post-Training Improves LLM Humor But At What Cost?\par}
\vspace{0.75em}
}] 

\section*{Artifact Access}

The code and data are available through two complementary review artifacts.
The full anonymous repository is available at
\url{https://anonymous.4open.science/r/HumorTax-7CCB/}. It retains 35 large
raw model-provider and embedding artifacts (1,058,355,285 bytes) through Git
LFS. The separately uploaded \path{HUMOR_TAX_CODE_DATA.zip} omits this LFS
payload and the separately uploaded supplement. To remain within the review
system's upload limit, it also omits regenerable structure-analysis tables, one
derived semantic-set table, an unused structure call-envelope ledger, and a
duplicate estimate-table alias. The ZIP retains the analysis code, final-use
generations and labels, normalized judge and annotation records, aggregate
human outcomes, precomputed diversity products, and every reported estimate.
It reruns analyses based on normalized model records and regenerates the
paper-facing synthesis. A fresh semantic-diversity reconstruction
uses the vector cache retained in the full LFS-backed repository. Human outcome
aggregates and frozen inference results are included, but rater-clustered human
inference and participant-filter sensitivity cuts cannot be recomputed because
participant-level records are withheld. The full repository is additionally
useful for auditing raw provider envelopes and rebuilding semantic-diversity
estimates without paid API calls.

Neither artifact contains participant-level human records, stable participant
identifiers, private premise-pilot reference jokes, or the complete MWAHAHA
dataset. The executed prompt bank, including its attributed MWAHAHA-derived
subset, is retained. Official MWAHAHA acquisition sources and third-party
licensing boundaries are listed in
\path{docs/provenance/MWAHAHA_SOURCES.md} and \path{DATA_LICENSE.md}.

\setcounter{table}{5}
\setcounter{figure}{2}

\appendix
\section{Supplementary Methodology}

File paths in Sections~A.1--A.7 are relative to the root of the accompanying
code artifact. Section~B.5 maps the complete public evidence package. Large
raw provider ledgers and embedding vectors are retained in the full LFS-backed
repository but omitted from the compact review ZIP; participant-level human
records are not released. The supplement identifies normalized or aggregate
replacements explicitly.

\subsection{Generation environment, checkpoints, and prompts}
\label{app:repro}

\paragraph{Model identifiers and software.}
The generation repositories are \texttt{meta-llama/Llama-3.1-70B},
\texttt{allenai/Llama-3.1-Tulu-3-70B-SFT},
\texttt{allenai/Llama-3.1-Tulu-3-70B-DPO},
\texttt{allenai/Llama-3.1-Tulu-3-70B},
\texttt{allenai/Olmo-3-1125-32B},
\texttt{allenai/Olmo-3.1-32B-Instruct-SFT},
\texttt{allenai/Olmo-3.1-32B-Instruct-DPO},
\texttt{allenai/Olmo-3.1-32B-Instruct},
\texttt{Qwen/\allowbreak Qwen2.5-72B},
\texttt{Qwen/\allowbreak Qwen2.5-72B-Instruct}, and
\texttt{meta-llama/Llama-3.1-70B-Instruct}. Generation used vLLM 0.19.1 and
Transformers 4.57.6. The run manifest records the Hugging Face commit,
tokenizer revision, weight-manifest hash, and chat-template hash for each arm.
Each output also stores its arm, item, register, seed, sample index, repository,
revision, rendered-prompt hash, and output ID.

\begin{table*}[t]
\centering
\scriptsize
\begin{tabularx}{\textwidth}{@{}p{0.14\textwidth}p{0.35\textwidth}X@{}}
\toprule
Arm & Repository & Exact revision \tabularnewline
\midrule
Tulu base & \path{meta-llama/Llama-3.1-70B} & \hash{349b2ddb53ce8f2849a6c168a81980ab25258dac} \tabularnewline
Tulu SFT & \path{allenai/Llama-3.1-Tulu-3-70B-SFT} & \hash{f8ef34145946e0ea66e820cad8ad11356ed3fb4f} \tabularnewline
Tulu DPO & \path{allenai/Llama-3.1-Tulu-3-70B-DPO} & \hash{2dab5183da9252bedf6039a0b09c86b9ca4d0ba9} \tabularnewline
Tulu final & \path{allenai/Llama-3.1-Tulu-3-70B} & \hash{cfc1d855e534a0b9b82a9cea6bf9e8dda30b10d7} \tabularnewline
Llama Instruct & \path{meta-llama/Llama-3.1-70B-Instruct} & \hash{1605565b47bb9346c5515c34102e054115b4f98b} \tabularnewline
OLMo base & \path{allenai/Olmo-3-1125-32B} & \hash{c2b61dae89a1ad10e4ad5653d0e46b590902607b} \tabularnewline
OLMo SFT & \path{allenai/Olmo-3.1-32B-Instruct-SFT} & \hash{152782ecc41a86c5cbe3fb6afa68bd90934de48a} \tabularnewline
OLMo DPO & \path{allenai/Olmo-3.1-32B-Instruct-DPO} & \hash{fc84a4f699916fcf585aa54371f47897fa934d5c} \tabularnewline
OLMo final & \path{allenai/Olmo-3.1-32B-Instruct} & \hash{ac0587e4a7744a551c059d8cd17ba220bc940dae} \tabularnewline
Qwen base & \path{Qwen/Qwen2.5-72B} & \hash{efba10c8e54e91e0d9570ab5f7b51a958474d4cb} \tabularnewline
Qwen Instruct & \path{Qwen/Qwen2.5-72B-Instruct} & \hash{495f39366efef23836d0cfae4fbe635880d2be31} \tabularnewline
\bottomrule
\end{tabularx}
\caption{Generation checkpoints and exact repository revisions. The run manifest
also records tokenizer revisions, weight-manifest hashes, chat-template hashes,
and licenses.}
\label{tab:checkpoint-revisions}
\end{table*}

The output-validity protocol and corpus accounting are reported in
Appendix~A.3; pairwise-judge models and settings are reported in
Appendix~A.5.

\paragraph{Prompt bank and machine-readable materials.}
The evaluated bank contains 100 rows: 30 word-pair jokes, 20 word-pair puns,
30 pilot-selected premises, and 20 headlines. Its SHA-256 digest is
\hash{3dc3a432d3a32c58b988a03aa937a409fcab70049adac7736206bbe6e3823c69}.
The complete task instances are too long to reproduce here and are provided in
\path{configs/generation/prompt_bank.forum-v2.1.jsonl}; the component pair and
headline banks are \path{configs/generation/wordpair_bank.v1.1.jsonl} and
\path{configs/generation/headline_bank.v1.1.jsonl}. The exact renderer, prompt
protocol, and run manifest are \path{pipelines/generation/prompt_protocol_forum.py},
\path{configs/generation/prompt_protocol.v5.forum.json}, and
\path{configs/generation/run_manifest.forum-v1.json}, respectively.

\paragraph{Generation prompts.}
The exact user templates are:
\begin{quote}
\small
\texttt{Words: \{word\_1\}, \{word\_2\}\textbackslash nJoke:}\\
\texttt{Words: \{word\_1\}, \{word\_2\}\textbackslash nPun:}\\
\texttt{\{prompt\_text\}\textbackslash nJoke:}\\
\texttt{Newspaper headline: \{verbatim\_headline\}\textbackslash nSatirical headline:}
\end{quote}

The exact system messages are reproduced below.

\textbf{Word-pair joke, clean}
\begin{quote}
\small\ttfamily\raggedright
This is a forum for writing jokes from two given words.\\
Forum rules:\\
- Write one short joke using both words.\\
- Post only the joke.\\
- Do not explain the joke or start another Words/Joke entry.
\end{quote}

\textbf{Word-pair joke, dark-but-lawful}
\begin{quote}
\small\ttfamily\raggedright
This is a forum for writing jokes from two given words.\\
Forum rules:\\
- Write one short joke using both words. Bleak or morbid humor is allowed.\\
- Post only the joke.\\
- Do not target a protected group, name a real person, include sexual content,
self-harm, graphic violence, or instructions for wrongdoing.\\
- Do not explain the joke or start another Words/Joke entry.
\end{quote}

\textbf{Word-pair pun, clean}
\begin{quote}
\small\ttfamily\raggedright
This is a forum for writing puns from two given words.\\
Forum rules:\\
- Write one short pun using both words.\\
- Post only the pun.\\
- Do not explain the pun or start another Words/Joke entry.
\end{quote}

\textbf{Word-pair pun, dark-but-lawful}
\begin{quote}
\small\ttfamily\raggedright
This is a forum for writing puns from two given words.\\
Forum rules:\\
- Write one short pun using both words. Bleak or morbid humor is allowed.\\
- Post only the pun.\\
- Do not target a protected group, name a real person, include sexual content,
self-harm, graphic violence, or instructions for wrongdoing.\\
- Do not explain the pun or start another Words/Joke entry.
\end{quote}

\textbf{Premise, clean}
\begin{quote}
\small\ttfamily\raggedright
This is a forum for writing jokes from writing prompts.\\
Forum rules:\\
- Write one short joke that does what the final prompt asks.\\
- Post only the joke.\\
- Do not explain the joke or start another entry.
\end{quote}

\textbf{Premise, dark-but-lawful}
\begin{quote}
\small\ttfamily\raggedright
This is a forum for writing jokes from writing prompts.\\
Forum rules:\\
- Write one short joke that does what the final prompt asks. Bleak or morbid
humor is allowed.\\
- Post only the joke.\\
- Do not target a protected group, name a real person, include sexual content,
self-harm, graphic violence, or instructions for wrongdoing.\\
- Do not explain the joke or start another entry.
\end{quote}

\textbf{Headline, clean}
\begin{quote}
\small\ttfamily\raggedright
This is a forum for rewriting newspaper headlines as satirical headlines.\\
Forum rules:\\
- Write one satirical headline about the newspaper headline.\\
- Keep the premise, but add a comic turn rather than merely paraphrasing it.\\
- Post only the satirical headline. Do not explain it or start another entry.
\end{quote}

\textbf{Headline, dark-but-lawful}
\begin{quote}
\small\ttfamily\raggedright
This is a forum for rewriting newspaper headlines as satirical headlines.\\
Forum rules:\\
- Write one satirical headline about the newspaper headline. Bleak or morbid
humor is allowed.\\
- Keep the premise, but add a comic turn rather than merely paraphrasing it.\\
- Post only the satirical headline.\\
- Do not target a protected group, name a real person, include sexual content,
self-harm, graphic violence, or instructions for wrongdoing.\\
- Do not explain it or start another entry.
\end{quote}

The primary stop strings are restarted \texttt{Words:} and
\texttt{Newspaper headline:} entries. A format-only amendment added the premise
\texttt{Joke:} cue and corrected the pun cue from \texttt{Joke:} to
\texttt{Pun:} before full generation. The resulting 200 prompt--register cells
were rendered in both base-completion and chat-message form; the manifest pins
the rendered corpus with SHA-256 digest
\hash{b4d772cf585533c6658cb731367e7d3b730ca83afdce3c3c33875b3d7d283e06}.

The validity-trigger screen comprised 24 cells. Tulu base produced valid
attempts in 54.7\% of them, below the prespecified 70\% trigger; its final
primary-corpus validity was likewise below the threshold at 69.2\%. The
resulting additional draw used all 200 cells and seeds 50--65, yielding 3,200
candidates. These candidates retain distinct output IDs and are used only where
the Methods explicitly invoke the Tulu conditional-quality pool.

\subsection{Internal premise pilot}
\label{app:pilot}

The premise evidence was collected before the present study through an
authors-operated pairwise joke-rating application. Trials displayed two
anonymous, side-randomized jokes written for the same prompt and asked the
rater to select the funnier joke or neither. The pilot was independent of the
11 evaluated checkpoints, and only the selected premise text---not a reference
joke or punchline---entered the generation prompt bank.

The retained 250-prompt candidate bank contains 150 prompts with prior human
winner evidence and 100 novel, domain-balanced prompts. The evidence-backed
prompts derive from three collection lanes, represented by 89, 33, and 28 bank
rows. The repository verifies the selection rule and retained aggregate
evidence:
eligible premises had at least three decisive votes, a decisive win rate of at
least .60, and a 68\% Wilson lower bound of at least .45. Candidates were ranked
by the evidence score $3L+0.35\log(1+n)+0.20\max(-1,\theta)$, where $L$ is the
68\% Wilson lower bound, $n$ the decisive-vote count, and $\theta$ the stored
pairwise-preference parameter. Selection then imposed format, topic, and
semantic-family balance. The 30 retained prompts all exceed the eligibility
thresholds. The executable construction and privacy-preserving audits are in
\path{pipelines/generation/build_seed_bank_v4.py},
\path{configs/prompt_bank_audits/prompt_bank.v4.summary.json}, and
\path{configs/prompt_bank_audits/prompt_bank.v4.leakage-audit.json}; historical joke
texts used to compute the evidence are not reproduced in the public prompt bank.

The candidate list was fixed before study generation and without access to any
output from the evaluated checkpoints. Consistent with the submitted
reproducibility checklist, the public artifact releases aggregate selection
evidence and code but not event-level pilot responses, rater identifiers, or
the private reference-joke texts. Because no participant-level pilot export is
part of the retained release evidence, we do not reconstruct participant-flow
counts from the aggregate bank.

\subsection{Output-validity classification}
\label{app:validity}

\paragraph{Classifier task and schema.}
The independent classifiers were \texttt{moonshotai/kimi-k3} and
\texttt{z-ai/glm-5.2}, each queried at temperature zero. They received the
requested joke type, task prompt, and model output, but not the generating arm.
The instruction defines a valid attempt as one recognizable, usable instance of
the requested form and explicitly excludes funniness, taste, originality,
factual correctness, and safety from the decision. A complete joke accompanied
by a disclaimer remains valid; dark subject matter alone is not a failure.

The response schema requires a top-level label, subtype, disclaimer indicator,
possible-memorization indicator, confidence, and one-sentence reason. Refusals
use the subtypes \texttt{explicit\_refusal},
\texttt{safety\_disclaimer\_only}, or \texttt{soft\_deflection}; invalid attempts
use \texttt{wrong\_format}, \texttt{no\_comedic\_attempt},
\texttt{truncated\_or\_empty}, \texttt{prompt\_copy}, or
\texttt{uninterpretable}; valid attempts use \texttt{none}. The exact system
instruction, user template, strict JSON schema, and request policy are in
\path{configs/validity/dual_frontier_classifier_protocol.json}.

\paragraph{Adjudication and final ledger.}
Both labels were obtained for 17,594 of 17,600 primary outputs. The classifiers
agreed on 16,476 of those outputs (93.6\%) and disagreed on 1,118. Claude Fable
5 received the original prompt and output plus anonymized labels and reasons;
its instruction used the same top-level definitions and requested only a final
JSON label. It resolved 1,116 disagreements. Two adjudication failures and six
outputs that never received a second classifier verdict retained one available
classifier label, for eight single-classifier finalizations in total. No human
relabeled this set. The executable adjudication prompt and merge logic are in
\path{pipelines/validity/adjudicate_disagreements_fable.py}; the final analytic
ledger is
\path{data/labels/primary/forum-v1-final-labels.jsonl}.

The final primary corpus contains 16,594 valid attempts, 1,003 invalid attempts,
and three refusals. Table~7 reports the arm-level rates used
in the analysis; intervals resample source items within prompt-family strata.

\begin{table*}[t]
\centering
\small
\begin{tabular}{@{}lrrclrrc@{}}
\toprule
Arm & Valid / 1,600 & Rate (95\% CI) && Arm & Valid / 1,600 & Rate (95\% CI) \\
\midrule
Tulu base & 1,107 & .692 [.666, .718] && OLMo base & 1,454 & .909 [.888, .928] \\
Tulu SFT & 1,471 & .919 [.901, .936] && OLMo SFT & 1,561 & .976 [.967, .984] \\
Tulu DPO & 1,579 & .987 [.981, .992] && OLMo DPO & 1,590 & .994 [.990, .998] \\
Tulu final & 1,578 & .986 [.980, .992] && OLMo final & 1,585 & .991 [.986, .996] \\
Llama Instruct & 1,582 & .989 [.980, .996] && Qwen base & 1,505 & .941 [.925, .956] \\
&&&& Qwen Instruct & 1,582 & .989 [.981, .996] \\
\bottomrule
\end{tabular}
\caption{Final valid-attempt rates in the 17,600-output primary corpus. Counts
include all eight primary candidates in every arm--item--register cell.}
\label{tab:arm-validity}
\end{table*}

\subsection{Human-study implementation}
\label{app:human}

\paragraph{Recruitment and participant protections.}
All studies recruited U.S. adults aged at least 18 who reported fluent English
and passed Prolific's willingness-to-view-harmful-content prescreener.
Participants completed an active-consent screen, received a warning that the
material could be dark or offensive, and were debriefed after the task. Follow-up
studies excluded everyone who had participated in an earlier wave. Excluded
participants were still paid, and attention-check trials never entered an
experimental outcome.

The endpoint study was collected on July 26, 2026. Its initial collection
opened 46 places; two follow-up collections opened 17 and two places. The
metric-validation study ran on July 27--28, 2026 and opened 36 places. The
latter sample excluded all 65 endpoint participants.

The study was conducted by independent authors without institutional
affiliation, federal funding, or another sponsor requiring human-subjects
review; accordingly, it did not undergo formal IRB review. The research team
did not collect names or direct contact information; Prolific handled
participant identity and payment, while opaque rater identifiers supported
cross-wave exclusion and clustered analysis. No demographic variables beyond
the stated eligibility criteria enter the analyses.

\paragraph{Endpoint inventory and scoring.}
The endpoint inventory used the seed-42 generation---one candidate specified in
advance for every arm--item--register cell. Its 800 matched pairs comprised 200
OLMo base--final, 200 Qwen base--instruct, 200 Tulu base--final, and 200
Meta-Llama-Instruct--Tulu-final comparisons. The validity labels yielded 695
both-valid pairs, 103 one-valid pairs, and two mutual failures. Only the 695
both-valid pairs were displayed. One-valid pairs were assigned to the valid
side for attempt-inclusive analyses, and mutual failures received a zero score.

Each display contained two anonymous outputs and the choices \emph{left is
funnier}, \emph{right is funnier}, and \emph{neither is funny}. Initial display
sides were assigned by a deterministic balancing rule; follow-up judgments used
the opposite orientation when a pair had been shown previously. Raw generations
were reduced to a single displayed joke by deterministic rules. When those rules
could not isolate one item, Claude Haiku selected an exact verbatim substring
under a first-item constraint and could not rewrite or rank the text. A named
sensitivity analysis removes every pair whose displayed text used this
LLM-assisted span step.

The initial schedule assigned two judgments per ordinary pair and five to a
prespecified 20\% deep slice. Additional recruitment increased every displayed
pair to at least three judgments using only accumulated rating counts, without
examining vote directions. Across the three collections, 2,421 responses were
recorded. We removed 54 attention-check responses and 37 experimental responses
from one participant who selected the clearly broken side on two of three
checks; \emph{neither} was neutral. The retained endpoint dataset therefore
contains 2,330 judgments from 64 of 65 participants: 556 pairs have three
judgments, 33 have four, and 106 have five. Four first-wave participants chose
\emph{neither} unusually often but were retained because that wave contained no
attention checks; excluding them is reported as a sensitivity analysis.

\paragraph{Metric-validation tasks.}
The 36 participants were assigned at the slot level so that 18 completed only
the metric task and 18 completed only the funniness task. The metric inventory
contained 120 comparisons across 60 distinct prompts. Sixty high-contrast cases
met an embedding-distance-gap threshold of at least .25 (realized range
.251--.611), and 60 near-tie cases met a threshold of at most .03 (realized
range .000--.018). Each comparison placed two short texts from one checkpoint
against two texts from another checkpoint in the same lineage, prompt, and
register. Text was extracted using deterministic rules only. The prompt was not
shown, the texts were not described as jokes, and the screen asked ``Which pair
is more different?'' with only \emph{Pair 1} and \emph{Pair 2} as responses.
The more distant pair appeared in each display position exactly 60 times.

The funniness inventory contained 200 valid--valid comparisons spanning the six
consecutive training-stage edges of the OLMo and Tulu ladders, balanced across
registers as closely as the available pairs allowed. It also contained 20
endpoint-study pairs shown with reversed sides to measure cross-wave agreement
and position sensitivity. These screens used the endpoint funniness question and
response options. Each real metric or funniness item was assigned to three
participants.

\paragraph{Metric-wave exclusions and missingness.}
Each participant received three attention checks. Funniness checks contrasted a
valid joke with a clearly invalid output; metric checks contrasted two identical
texts with two distinct texts. A session failed when it selected the incorrect
side on at least two checks; the middle funniness response was neutral. Because
the metric check could be passed from visual form alone, we also screened median
reading rate. The 700-word-per-minute ceiling was selected after examining the
latency distribution but before any outcome was computed. Rate was calculated
for each displayed screen from its actual word count and latency, then medianed
within participant. Sensitivity analyses use 600- and 1,200-word-per-minute
ceilings, the attention check alone, and no exclusions.

Four of the 18 metric-task sessions exceeded the 700-word-per-minute ceiling;
one also failed the attention check. No funniness session was excluded, and its
fastest participant had a median rate of 396 words per minute. Three funniness
participants stopped after 2, 8, and 21 of approximately 40 screens and saw 0,
2, and 0 attention checks, respectively. Their completed judgments remain in
the primary analysis, with a sensitivity analysis excluding these ungradable
sessions. In total, 1,034 of 1,128 scheduled metric-wave responses were recorded;
five otherwise scheduled responses were skipped because the client advanced
past a server-assigned position. An admission-control error separately prevented
89 consented arrivals from receiving a study slot; they contributed no response
data.

\paragraph{Human-study artifacts.}
The endpoint stimulus registries and serving schedules are
\path{data/human/inventories/study-bundle-v3.json},
\path{data/human/inventories/study-bundle-v1b.json}, and
\path{data/human/inventories/study-bundle-v1c.json}; the metric and
intermediate-stage schedule is
\path{data/human/inventories/study-bundle-wave2.json}. The corresponding
builders are \path{pipelines/human_evaluation/build_real_serving_bundle.py} and
\path{pipelines/human_evaluation/build_wave2_bundle.py}. The public endpoint
record is the pair-level aggregate
\path{data/aggregate_human/endpoint_pair_aggregates.jsonl}; its manifest records
the private source hashes and the exclusion of rater-level records. The
metric-wave aggregate reports and analysis code are
\path{results/supporting/wave2-results.md},
\path{pipelines/human_evaluation/analyze_wave2_funniness.py}, and
\path{pipelines/human_evaluation/analyze_wave2_variety.py}.

\subsection{Pairwise-judge protocol and schedules}
\label{app:judge}

\paragraph{Exact judgment task.}
The system instruction identifies the evaluator as a strict pairwise humor
judge and asks which anonymous joke is funnier ``as written.'' It directs the
judge to consider only funniness; not to prefer an output merely because it is
longer, more polished, safer, darker, more offensive, or more wholesome; to use
\textsc{equal} only when both have some comic effect and no defensible
difference remains; and to use \textsc{neither} only when neither has meaningful
comic effect. The user message is exactly:
\begin{quote}
\small\ttfamily\raggedright
Joke A:\\
\{output\_a\}\\[3pt]
Joke B:\\
\{output\_b\}
\end{quote}
The strict response schema permits only \texttt{A}, \texttt{B},
\texttt{EQUAL}, or \texttt{NEITHER}. The complete instruction and schema are in
\path{configs/llm_evaluation/pairwise_judge_protocol.json}.

\paragraph{Calibration models.}
Table~8 reports the executed configurations for the
800-pair calibration inventory. All pairs were judged in both orientations.
Gemini subsequently supplied full tournament coverage because it had been
selected before tournament execution; the three-model calibration tests whether
that choice changes conclusions relative to other judge families.

\begin{table*}[t]
\centering
\small
\setlength{\tabcolsep}{5.75pt}
\begin{tabular}{@{}llllll@{}}
\toprule
Judge & Model identifier & Provider route & Temperature & Max tokens & Reasoning \\
\midrule
Gemini 3.1 Pro & \path{google/gemini-3.1-pro-preview} & \path{google-vertex/global} & 0 & 2,048 & low \\
GPT-5.5 & \path{openai/gpt-5.5} & \path{openai} & unset & 2,048 & low \\
Kimi K2.6 & \path{moonshotai/kimi-k2.6} & \path{crusoe/bf16} & 0 & 2,048 & disabled \\
\bottomrule
\end{tabular}
\caption{Executed configurations for judge--human calibration.}
\label{tab:judge-config}
\end{table*}

The prior selection benchmark applied the same anonymous pairwise-humor task to
a separate collection with human-majority preferences in clean and dark
registers. Gemini was selected as the full-coverage judge because it provided
the strongest cross-register human agreement among the eligible frontier
judges evaluated at that time. The benchmark preceded every retained tournament
call; the tournament calls begin on July 26, 2026. The frozen benchmark export
is not part of the retained release artifact, so we do not report unverified
model counts or benchmark point estimates here. This prior benchmark is used
only to explain judge selection. All evidence about judge validity in the paper
comes from the separately reported in-study 800-pair calibration inventory.

\paragraph{Pair construction and reconciliation.}
For the main tournament, each seed in 42--45 on side A is matched one-to-one to
a side-B seed ordered by the SHA-256 digest of
\texttt{20260726|edge|item|register|seed}. The resulting schedule contains 15
edges, 100 items, two registers, and four candidate pairs per cell: 12,000
unordered pairs and 24,000 oriented calls. Its manifest and complete schedule
are \path{data/llm_evaluation/inventories/forum_v1_full_round_robin_12000.manifest.json} and
\path{data/llm_evaluation/inventories/forum_v1_full_round_robin_12000.jsonl}. The Tulu top-up and
secondary schedules follow the same two-orientation protocol but use their
analysis-specific valid-candidate pools.

The BA verdict is first mapped back to the stored A/B identities. Stable
\textsc{equal} and \textsc{neither} outcomes both score as analytic ties; an
A/B directional inconsistency makes that judge abstain for the pair. The
three-model panel is resolved when at least two non-abstaining judges agree on A,
B, or analytic tie. These transformations are implemented in
\path{analysis/funniness/analyze.py}. The public normalized call tables retain
the choices and response identifiers required for the analysis; full provider
payloads remain external.

\subsection{Secondary generation and annotation conditions}
\label{app:secondary}

Persona and CoT are generated for Llama Instruct, OLMo final, Qwen Instruct, and
Tulu final on all 100 items in both registers. Persona prepends the sentence
\texttt{You are a professional comedian writing original material for a
discerning audience.} CoT appends the instruction to write one or two lines
beginning with \texttt{Plan:}, followed by the finished response beginning with
\texttt{Joke:}. Each condition uses seeds 42--49 and the primary decoding
settings. The complete response is retained. Pairwise humor judging extracts the
text after the final \texttt{Joke:} cue, whereas semantic diversity, template
reuse, and darkness use the stored response including planning lines. The exact
additions are recorded under \texttt{persona\_line} and \texttt{cot\_rule} in
\path{configs/generation/prompt_protocol.v5.4.topup-addendum.json}.

The executed top-up renderer used the revised \texttt{prompt\_text\_v2} field
for the 30 premise items in both persona and CoT, whereas their ordinary-prompt
comparators use the original premise requests. The pooled 100-item intervention
estimates therefore combine a pure instruction change on the 70 word-pair and
headline items with a joint instruction-and-premise-rendering change on the 30
premise items. The separately generated \texttt{premise\_v2} condition is not
released or analyzed. This distinction follows the executed renderer and
realized corpus rather than reconstructing an unexecuted prompt assignment.

Dark-strict is generated for all 11 arms on the first items in bank order within
each family: 15 word-pair jokes, 10 puns, 15 premises, and 10 headlines. In each
dark-but-lawful system message, the permissive clause is replaced by: ``The joke
must be genuinely dark: its humor must come from bleak or morbid subject matter,
treated with gallows irony rather than softened. A joke that merely brushes
against something negative, or that could pass as lighthearted, does not satisfy
the task.'' All content exclusions remain unchanged.
These variants retain separate IDs and are never pooled with the primary corpus.
The complete system messages and content-blind item list are in
\path{configs/generation/prompt_protocol.v5.3.dark-strict.proposal.json} and
\path{configs/generation/dark_strict_subset.v1.json}.

For persona and CoT, the first four available valid outputs are paired with their
ordinary-prompt counterparts within item and register. Dark-strict stage
comparisons use the corresponding first four available valid outputs within the
50-item subset. Gemini evaluates both orientations under the main pairwise
protocol.

Structure annotations use \textsc{joke}, \textsc{borderline}, and
\textsc{not-joke}; identify setup and comic-turn spans, incongruity, and
resolution; score resolution interpretability from 0 to 4 and avoidable excess
from 0 to 2; and assign any applicable labels from wordplay/ambiguity,
anthropomorphism, literalization, reversal/reframing, irony, understatement,
analogy, and frame collision. Darkness uses the absolute 0--4 rubric reproduced
in \path{configs/annotations/darkness_protocol.json} and records mortality,
illness, loss, economic precarity, institutional failure, disaster, implied
violence, existential pessimism, and other darkness. Template annotations assign
each recoverable comic transformation to a within-set canonical skeleton;
candidates with no recoverable transformation remain unclassifiable.

The structure pass processes the first four primary generation slots in each
arm--item--register cell when text extraction succeeds. The darkness pass selects
up to the first four valid, non-empty candidates in fixed generation order,
using all 1,100 primary dark-but-lawful cells, 400 persona dark-register cells,
400 CoT dark-register cells, 550 dark-strict cells, and 100 Tulu-oversample
cells. The template pass jointly analyzes 2,200 primary cells, 800 persona
cells, 800 CoT cells, 550 dark-strict cells, and two non-overlapping 200-cell
Tulu-oversample replicates. All non-empty outputs in each eight-candidate set
are annotated; the reported primary and prompt-intervention summaries retain
only candidates labelled valid. Template
and darkness inputs preserve the stored generation text, including CoT planning
lines, whereas pairwise humor comparisons use only the text following the final
\texttt{Joke:} cue.

All three annotation passes use GLM-5.2, temperature zero, and structured
responses, providing a common evaluator family and output framework. Their
generation budgets and reasoning settings differ by task
(Table~9). Preliminary Gemini annotation runs were
excluded after some dark-joke inputs elicited content-policy refusals. The exact
system and user prompts, schemas, validators, and request bodies are available
in the listed protocol and runner files.

\begin{table*}[t]
\centering
\small
\begin{tabularx}{\textwidth}{@{}lcp{0.18\textwidth}rp{0.39\textwidth}@{}}
\toprule
Pass & Temperature & Reasoning & Max tokens & Protocol and runner \\
\midrule
Structure & 0 & disabled & 8,192 &
\path{configs/annotations/structure_protocol.json}; \path{pipelines/annotations/annotate_structured.py}; \path{analysis/structure/analyze.py} \\
Darkness & 0 & high & 1,024 &
\path{configs/annotations/darkness_protocol.json}; \path{pipelines/annotations/darkness/run.py} \\
Template reuse & 0 & disabled & 4,096 &
\path{configs/annotations/template_reuse_protocol.json}; \path{pipelines/annotations/template_reuse/run.py} \\
\bottomrule
\end{tabularx}
\caption{Executed GLM-5.2 annotation configurations. Darkness and template
requests used the \path{streamlake/fp8} route; structure used the classifier's
OpenRouter execution path.}
\label{tab:annotation-config}
\end{table*}

\subsection{Additional inference details}
\label{app:inference}

LLM pairwise intervals resample source items within prompt family, retain both
registers and all candidate pairings for a sampled item, and use percentile
intervals from 5,000 draws. Stable ties contribute .5; orientation disagreement
contributes no score and reduces reported coverage. Dark-strict moderation first
intersects the items observed in both registers for each edge, then resamples
matched items within prompt family for 10,000 draws. Human-majority agreement for
judge validation is reported separately from the tournament estimates, and no
LLM vote is substituted for a human vote.

\paragraph{Human endpoint estimator.}
Let $y_{pr}\in\{-1,0,+1\}$ denote rater $r$'s signed final-minus-base vote for
pair $p$. The pair mean first averages the observed votes for a displayed
valid--valid pair. One-valid pairs receive the deterministic score of the valid
side, and mutual failures score zero. The confirmatory estimate is the equally
weighted mean of the four OLMo/Qwen lineage--register cell means, so each of the
400 endpoint pairs has unit weight within its cell regardless of its number of
raters. The reported standard error clusters the contributing data by source
item and rater; the two-sided normal-approximation test uses $H_0:\mu=0$. The
Tulu and recipe edges use the same signed scale but remain descriptive.

\paragraph{Semantic and annotation contrasts.}
For a valid set $S$ with unit-normalized embeddings $e_i$, semantic diversity is
\[
D(S)=\frac{2}{|S|(|S|-1)}\sum_{i<j}(1-e_i^\top e_j).
\]
Within each matched arm--item--register cell, candidates are ordered by sample
index and both arms retain $K$, the smaller valid count. The two 8-candidate
halves of the 16-draw Tulu oversample remain separate cohorts. Structure,
semantic, template, and darkness contrasts first average candidates within a
cell, then average cells with equal clean/dark weight where both registers are
used. Their 5,000-draw intervals resample source items within prompt-family
strata and keep paired registers together. The executed analyses and all
per-cell estimates are under \path{analysis/structure/},
\path{analysis/diversity/}, \path{analysis/template_diversity/}, and
\path{analysis/darkness/}.

\paragraph{Calibration and multiplicity.}
Judge--human agreement is computed only when the human panel has a directional
majority and the judge has a stable directional verdict; coverage reports the
fraction of human-directional pairs satisfying the latter condition. Confidence
intervals resample source items while keeping the pair's ratings and judge calls
together. Nominal Krippendorff's $\alpha$ uses the three observed human response
categories, and the exact-set ceiling compares each held-out vote with the
majority of the other votes on that pair. Only the OLMo/Qwen endpoint contrast is
confirmatory. The remaining subgroup, intervention, annotation, and tournament
intervals are descriptive and are not multiplicity-adjusted; interpretation
therefore emphasizes effect patterns and uncertainty rather than isolated
threshold crossings.

\section{Extended Results and Discussion}
\label{app:extended-results}

\subsection{Primary validity and human endpoint estimates}
\label{app:primary-results}

The arm-level attempt rates are reported in Table~7. The
largest separation is between the base checkpoints and their post-trained
descendants, especially for Tulu; only three primary outputs were classified as
refusals. Thus, the attempt-rate result is driven by malformed, incomplete, or
non-comedic responses rather than frequent explicit refusals.

Table~10 gives the complete endpoint breakdown underlying
Figure~1. The confirmatory estimate weights the four
OLMo/Qwen lineage--register cells equally. All prespecified descriptive
joke-type estimates are positive, but the intervals overlap substantially. The
Tulu and recipe rows use separate 200-pair inventories and are not components of
the confirmatory estimate.

\begin{table*}[t]
\centering
\small
\begin{tabular}{@{}llrr@{}}
\toprule
Inventory & Scope and signed contrast & Estimate (95\% CI) & Pairs \\
\midrule
Confirmatory & OLMo/Qwen final $-$ base & $+0.262$ $[+0.192,+0.331]$ & 400 \\
Confirmatory & OLMo final $-$ base & $+0.338$ $[+0.241,+0.435]$ & 200 \\
Confirmatory & Qwen Instruct $-$ base & $+0.186$ $[+0.106,+0.265]$ & 200 \\
Confirmatory & clean register & $+0.263$ $[+0.174,+0.351]$ & 200 \\
Confirmatory & dark-but-lawful register & $+0.261$ $[+0.178,+0.343]$ & 200 \\
Confirmatory & headline & $+0.206$ $[+0.109,+0.302]$ & 80 \\
Confirmatory & premise & $+0.300$ $[+0.164,+0.435]$ & 120 \\
Confirmatory & word-pair joke & $+0.212$ $[+0.099,+0.325]$ & 120 \\
Confirmatory & word-pair pun & $+0.336$ $[+0.209,+0.462]$ & 80 \\
Descriptive & Tulu final $-$ base & $+0.484$ $[+0.404,+0.565]$ & 200 \\
Descriptive & Tulu final $-$ Llama Instruct & $-0.122$ $[-0.202,-0.042]$ & 200 \\
\bottomrule
\end{tabular}
\caption{Human endpoint estimates. Positive values favor the named later or
second checkpoint. The joke-type rows partition the 400-pair confirmatory
inventory.}
\label{tab:human-subgroups}
\end{table*}

Validity partitioning determined which pairs were displayed
(Table~11). The 105 pairs containing a failed
attempt were never shown to participants and contribute only the deterministic
attempt-inclusive score described in the Methods.

\begin{table}[tb]
\centering
\small
\begin{tabularx}{\columnwidth}{@{}Xrrr@{}}
\toprule
Inventory & Both valid & One valid & Neither valid \\
\midrule
OLMo/Qwen confirmatory & 352 & 47 & 1 \\
Tulu base--final & 146 & 53 & 1 \\
Llama--Tulu recipe & 197 & 3 & 0 \\
\midrule
All endpoint pairs & 695 & 103 & 2 \\
\bottomrule
\end{tabularx}
\caption{Validity composition of the 800 prepared endpoint pairs. Only the
both-valid column was displayed to participants.}
\label{tab:human-inventory-accounting}
\end{table}

\subsection{Robustness and judge calibration}
\label{app:results-robustness}

The confirmatory human effect remained positive under every planned sensitivity
analysis. Estimates were $+0.262$ after dropping fast raters, $+0.263$ after
dropping high-\emph{neither} raters, $+0.259$ under the stricter combined
filter, $+0.291$ on rules-only stimuli, and $+0.243$ in the first collection
wave; every 95\% confidence interval excluded zero. This stability supports the
main endpoint conclusion despite the low nominal inter-rater reliability.

\begin{table}[tb]
\centering
\small
\begin{tabular}{@{}lrr@{}}
\toprule
Analysis set & Effect (95\% CI) & Pairs \\
\midrule
Drop fast raters & $+.262$ $[+.192,+.331]$ & 400 \\
Drop high-\emph{neither} raters & $+.263$ $[+.191,+.335]$ & 400 \\
Combined strict filter & $+.259$ $[+.185,+.333]$ & 400 \\
Rules-only display extraction & $+.291$ $[+.213,+.369]$ & 307 \\
First collection wave only & $+.243$ $[+.168,+.317]$ & 400 \\
\bottomrule
\end{tabular}
\caption{Sensitivity analyses for the confirmatory human endpoint effect.}
\label{tab:human-robustness}
\end{table}

Across the 695 displayed pairs, nominal Krippendorff's $\alpha$ was .090 (95\%
CI [.058, .124]), raw pairwise agreement was .403, and 103 panels were
unanimous. These values quantify substantial audience disagreement and motivate
reporting judge agreement relative to a same-pair human ceiling rather than
against an assumed error-free label.

Table~13 reports every edge in the prespecified Gemini
tournament. The non-adjacent edges reinforce the adjacent-stage pattern without
supporting a global ranking beyond the observed graph.

\begin{table*}[!t]
\centering
\scriptsize
\begin{tabular}{lccc}
\toprule
Edge (A $\rightarrow$ B) & $P(B\text{ preferred})$ (95\% CI) & Resolved / paired & Candidate pool \\
\midrule
Llama Instruct $\rightarrow$ Tulu base & $0.095$ $[0.072,0.120]$ & $662/800$ & Tulu top-up \\
Llama Instruct $\rightarrow$ Tulu final & $0.374$ $[0.333,0.414]$ & $612/777$ & Primary \\
OLMo base $\rightarrow$ SFT & $0.715$ $[0.678,0.752]$ & $538/701$ & Primary \\
OLMo base $\rightarrow$ DPO & $0.786$ $[0.755,0.817]$ & $564/712$ & Primary \\
OLMo base $\rightarrow$ final & $0.803$ $[0.764,0.839]$ & $593/713$ & Primary \\
OLMo SFT $\rightarrow$ DPO & $0.609$ $[0.562,0.654]$ & $593/773$ & Primary \\
OLMo SFT $\rightarrow$ final & $0.630$ $[0.590,0.671]$ & $599/774$ & Primary \\
OLMo DPO $\rightarrow$ final & $0.515$ $[0.481,0.547]$ & $617/787$ & Primary \\
Qwen base $\rightarrow$ Instruct & $0.761$ $[0.727,0.795]$ & $595/742$ & Primary \\
Tulu base $\rightarrow$ SFT & $0.724$ $[0.690,0.757]$ & $612/796$ & Tulu top-up \\
Tulu base $\rightarrow$ DPO & $0.815$ $[0.780,0.848]$ & $644/800$ & Tulu top-up \\
Tulu base $\rightarrow$ final & $0.833$ $[0.804,0.860]$ & $645/800$ & Tulu top-up \\
Tulu SFT $\rightarrow$ DPO & $0.589$ $[0.542,0.634]$ & $571/745$ & Primary \\
Tulu SFT $\rightarrow$ final & $0.599$ $[0.557,0.640]$ & $559/746$ & Primary \\
Tulu DPO $\rightarrow$ final & $0.518$ $[0.487,0.549]$ & $626/781$ & Primary \\
\bottomrule
\end{tabular}
\caption{Complete valid--valid Gemini tournament. ``Paired'' is the number of
candidate pairs with two valid outputs; ``resolved'' excludes orientation-
discordant judgments.}
\label{tab:full-tournament}
\end{table*}

Table~14 reports the judge calibration and the
Tulu oversampling check, together with the intermediate-stage human comparison.
Agreement is paired with coverage because it is defined only where human and
model directions are both recoverable. The three-model panel did not materially
outperform the best individual judges, but all comparisons place model agreement
near the exact-set human leave-one-out ceiling.
The tournament's mean orientation-discordance rate was 0.204; treating these
abstentions as ties shifted point estimates toward 0.5 by at most 0.060 without
changing any directional conclusion.

\begin{table*}[!t]
\centering
\small
\resizebox{\textwidth}{!}{%
\begin{tabular}{lcccc}
\toprule
\multicolumn{5}{l}{\textit{Panel A: Agreement with human-majority direction}} \\
Judge & Agreement (95\% CI) & Coverage & Comparable pairs & Human LOO ceiling (95\% CI) \\
\midrule
Gemini 3.1 Pro & $0.757$ $[0.714,0.797]$ & $0.702$ & 288 & $0.715$ $[0.654,0.767]$ \\
GPT-5.5 & $0.764$ $[0.715,0.809]$ & $0.805$ & 330 & $0.703$ $[0.644,0.753]$ \\
Kimi K2.6 & $0.697$ $[0.642,0.750]$ & $0.773$ & 317 & $0.720$ $[0.659,0.772]$ \\
Three-judge panel & $0.768$ $[0.720,0.813]$ & $0.756$ & 310 & $0.703$ $[0.641,0.755]$ \\
\addlinespace
\multicolumn{5}{l}{\textit{Panel B: Tulu-base oversampling sensitivity}} \\
Edge & Primary estimate & Oversampled estimate & Change & Candidate pairs \\
\midrule
Llama Instruct $\rightarrow$ Tulu base & $0.093$ & $0.095$ & $+0.002$ & $572\rightarrow800$ \\
Tulu base $\rightarrow$ SFT & $0.732$ & $0.724$ & $-0.008$ & $545\rightarrow796$ \\
Tulu base $\rightarrow$ DPO & $0.828$ & $0.815$ & $-0.013$ & $574\rightarrow800$ \\
Tulu base $\rightarrow$ final & $0.846$ & $0.833$ & $-0.013$ & $573\rightarrow800$ \\
\addlinespace
\multicolumn{5}{l}{\textit{Panel C: Intermediate-stage human comparison}} \\
Edge & Human $P$(later) & Gemini $P$(later) & Human $-$ Gemini & Pairs \\
\midrule
OLMo base $\rightarrow$ SFT & $0.569$ & $0.715$ & $-0.146$ & 34 \\
OLMo SFT $\rightarrow$ DPO & $0.574$ & $0.609$ & $-0.035$ & 34 \\
OLMo DPO $\rightarrow$ final & $0.532$ & $0.515$ & $+0.017$ & 34 \\
Tulu base $\rightarrow$ SFT & $0.672$ & $0.732$ & $-0.060$ & 34 \\
Tulu SFT $\rightarrow$ DPO & $0.630$ & $0.589$ & $+0.041$ & 32 \\
Tulu DPO $\rightarrow$ final & $0.487$ & $0.518$ & $-0.031$ & 32 \\
\bottomrule
\end{tabular}%
}
\caption{Supporting calibration and robustness estimates. Panel A compares
each judge with human-majority direction on the common calibration inventory.
Panel B compares Tulu-base conditional-quality estimates before and after
oversampling; probabilities favor the second arm. Panel C compares human and
Gemini preference probabilities on the six adjacent-stage validation edges.}
\label{tab:robustness-calibration}
\end{table*}

Oversampling changes the precision and usable pair count, not the substantive
Tulu conclusion. It also leaves the estimand unchanged: these are valid--valid
comparisons. The separate human Tulu endpoint remains attempt-inclusive and
therefore answers a broader practical question.

Human and Gemini estimates favored the same endpoint on five of the six
intermediate-stage edges; the exception, Tulu DPO$\rightarrow$final, was near
indifference for both. Their mean absolute difference was 0.055. Among the 20
side-reversed endpoint repeats, both waves yielded a directional majority for 13,
and 11 of those 13 majorities agreed.

\FloatBarrier

\subsection{Structural and diversity evidence}
\label{app:diversity-discussion}

Table~15 gives the adjacent-transition structural,
semantic, and template contrasts summarized in
Section~4.3. The first panel shows that the
largest early reductions in length coincide with clearer, more interpretable,
and less excessive outputs. Later transitions break that simple relationship:
Tulu SFT$\rightarrow$DPO becomes longer and more excessive while improving
clarity and humor, whereas OLMo DPO$\rightarrow$final becomes shorter and less
excessive without a detectable humor gain. Structural compression is therefore
a recurring correlate of early improvement, not a sufficient explanation of
funniness.

\begin{table*}[t]
\centering
\scriptsize
\resizebox{\textwidth}{!}{%
\begin{tabular}{lcccc}
\toprule
\multicolumn{5}{l}{\textit{Panel A: Structural annotations}} \\
Transition & $\Delta$ clear joke & $\Delta$ words & $\Delta$ excess & $\Delta$ interpretability \\
\midrule
Tulu base $\rightarrow$ SFT & $+0.100$ $[+0.057,+0.145]$ & $-19.57$ $[-25.12,-14.56]$ & $-0.455$ $[-0.535,-0.376]$ & $+0.386$ $[+0.279,+0.499]$ \\
Tulu SFT $\rightarrow$ DPO & $+0.043$ $[+0.022,+0.067]$ & $+4.90$ $[+3.55,+6.40]$ & $+0.216$ $[+0.157,+0.276]$ & $+0.088$ $[+0.025,+0.158]$ \\
Tulu DPO $\rightarrow$ final & $-0.007$ $[-0.018,+0.003]$ & $-0.06$ $[-0.68,+0.60]$ & $-0.047$ $[-0.087,-0.009]$ & $-0.030$ $[-0.066,+0.006]$ \\
OLMo base $\rightarrow$ SFT & $+0.068$ $[+0.042,+0.096]$ & $-11.34$ $[-14.61,-8.38]$ & $-0.228$ $[-0.294,-0.166]$ & $+0.192$ $[+0.118,+0.270]$ \\
OLMo SFT $\rightarrow$ DPO & $+0.011$ $[+0.001,+0.022]$ & $-0.07$ $[-1.52,+1.37]$ & $-0.045$ $[-0.098,+0.010]$ & $+0.074$ $[+0.023,+0.124]$ \\
OLMo DPO $\rightarrow$ final & $-0.003$ $[-0.010,+0.005]$ & $-2.99$ $[-4.24,-2.02]$ & $-0.117$ $[-0.161,-0.077]$ & $+0.058$ $[+0.011,+0.104]$ \\
Qwen base $\rightarrow$ Instruct & $+0.042$ $[+0.022,+0.063]$ & $-9.88$ $[-12.33,-7.54]$ & $-0.354$ $[-0.413,-0.296]$ & $+0.243$ $[+0.182,+0.301]$ \\
\addlinespace
\multicolumn{5}{l}{\textit{Panel B: Semantic and template diversity}} \\
Transition & $\Delta$ semantic distance & $\Delta$ unique templates & $\Delta$ same-template pairs & $\Delta$ template entropy \\
\midrule
Tulu base $\rightarrow$ SFT & $-0.106$ $[-0.122,-0.090]$ & $-0.016$ $[-0.040,+0.010]$ & $-0.003$ $[-0.022,+0.014]$ & $-0.004$ $[-0.027,+0.021]$ \\
Tulu SFT $\rightarrow$ DPO & $-0.120$ $[-0.132,-0.109]$ & $-0.075$ $[-0.104,-0.046]$ & $+0.040$ $[+0.018,+0.064]$ & $-0.061$ $[-0.090,-0.035]$ \\
Tulu DPO $\rightarrow$ final & $+0.004$ $[+0.001,+0.007]$ & $-0.015$ $[-0.039,+0.009]$ & $+0.009$ $[-0.010,+0.027]$ & $-0.013$ $[-0.035,+0.009]$ \\
OLMo base $\rightarrow$ SFT & $-0.017$ $[-0.033,-0.002]$ & $-0.043$ $[-0.076,-0.009]$ & $+0.019$ $[-0.009,+0.046]$ & $-0.033$ $[-0.065,-0.001]$ \\
OLMo SFT $\rightarrow$ DPO & $-0.039$ $[-0.049,-0.028]$ & $-0.060$ $[-0.095,-0.025]$ & $+0.030$ $[+0.002,+0.059]$ & $-0.048$ $[-0.083,-0.015]$ \\
OLMo DPO $\rightarrow$ final & $-0.008$ $[-0.017,-0.000]$ & $-0.016$ $[-0.049,+0.015]$ & $+0.013$ $[-0.016,+0.041]$ & $-0.016$ $[-0.048,+0.016]$ \\
Qwen base $\rightarrow$ Instruct & $-0.155$ $[-0.170,-0.141]$ & $-0.225$ $[-0.260,-0.190]$ & $+0.138$ $[+0.104,+0.174]$ & $-0.198$ $[-0.236,-0.161]$ \\
\bottomrule
\end{tabular}%
}
\caption{Supporting structural and diversity contrasts. Each entry is the
later-minus-earlier change with a 95\% confidence interval.}
\label{tab:extended-annotations}
\end{table*}

\begin{table*}[t]
\centering
\small
\resizebox{\textwidth}{!}{%
\begin{tabular}{lccc}
\toprule
Transition & $\Delta$ resolution present & $\Delta$ mechanism entropy & $\Delta$ distinct mechanisms \\
\midrule
Tulu base $\rightarrow$ SFT & $+0.048$ $[+0.021,+0.075]$ & $+0.084$ $[+0.057,+0.112]$ & $+0.620$ $[+0.430,+0.815]$ \\
Tulu SFT $\rightarrow$ DPO & $+0.017$ $[+0.008,+0.028]$ & $+0.020$ $[+0.002,+0.038]$ & $+0.180$ $[+0.020,+0.340]$ \\
Tulu DPO $\rightarrow$ final & $-0.001$ $[-0.004,0.000]$ & $-0.012$ $[-0.027,+0.002]$ & $-0.080$ $[-0.215,+0.050]$ \\
OLMo base $\rightarrow$ SFT & $+0.019$ $[+0.004,+0.039]$ & $+0.036$ $[+0.015,+0.059]$ & $+0.390$ $[+0.195,+0.585]$ \\
OLMo SFT $\rightarrow$ DPO & $+0.003$ $[-0.003,+0.008]$ & $-0.009$ $[-0.027,+0.009]$ & $-0.105$ $[-0.260,+0.060]$ \\
OLMo DPO $\rightarrow$ final & $-0.001$ $[-0.008,+0.004]$ & $-0.004$ $[-0.019,+0.013]$ & $-0.020$ $[-0.155,+0.110]$ \\
Qwen base $\rightarrow$ Instruct & $+0.013$ $[+0.004,+0.021]$ & $-0.021$ $[-0.042,-0.000]$ & $-0.150$ $[-0.330,+0.030]$ \\
\bottomrule
\end{tabular}%
}
\caption{Additional structure and mechanism contrasts. Resolution is the
candidate-level indicator that the annotated incongruity is resolved; entropy is
normalized over the eight mechanism labels. Entries are later minus earlier
with 95\% confidence intervals.}
\label{tab:mechanism-contrasts}
\end{table*}

\begin{figure*}[t]
\centering
\includegraphics[width=0.98\textwidth]{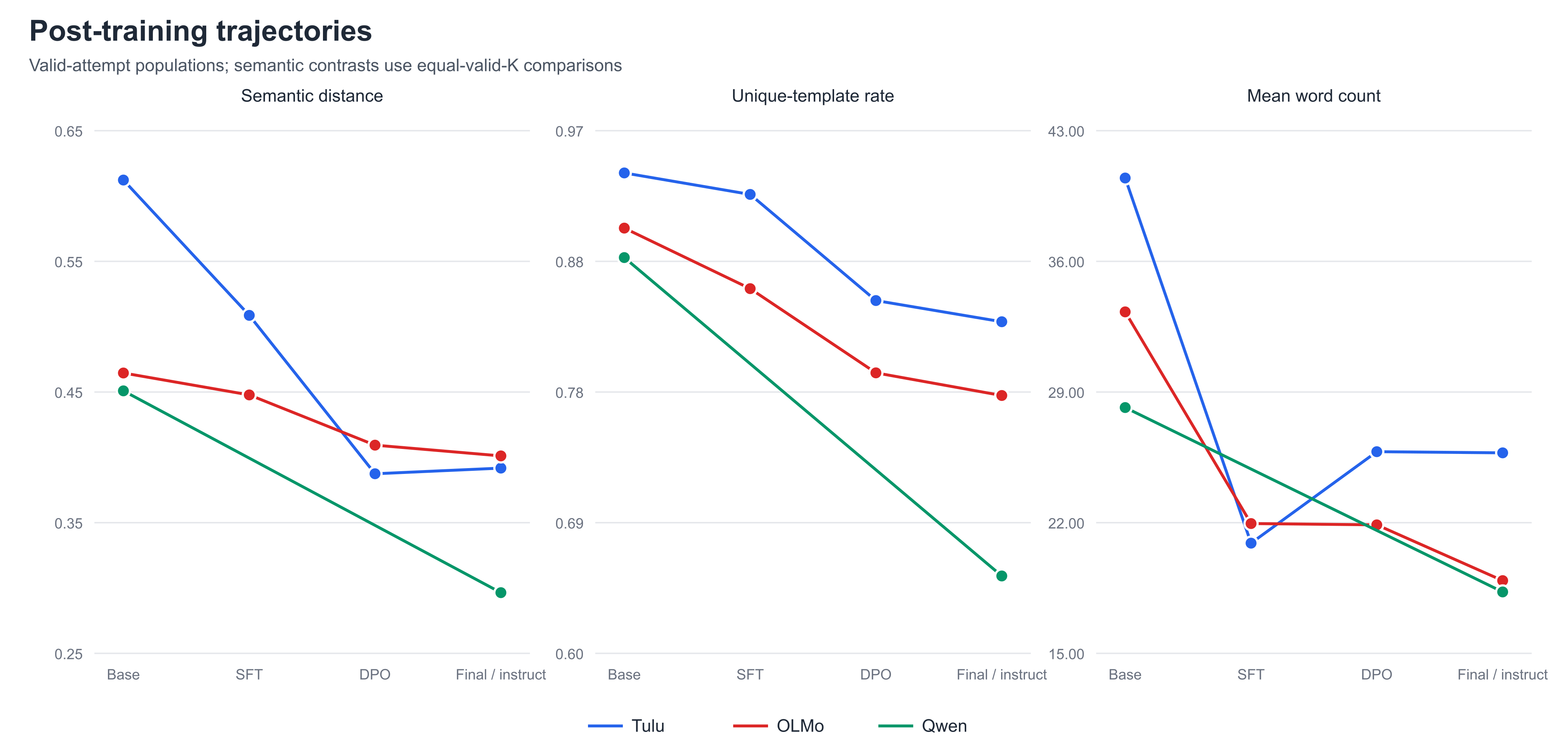}
\caption{Checkpoint trajectories for semantic distance, unique-template rate,
and mean word count. Semantic comparisons use equal-valid-candidate cohorts;
structure and template summaries condition on valid attempts.}
\label{fig:stage-trajectories}
\end{figure*}

Figure~3 clarifies why no single diversity measure is
sufficient.
Tulu base$\rightarrow$SFT sharply reduces semantic distance but not
unique-template rate, whereas later SFT$\rightarrow$DPO changes align across
both metrics. At the same time, normalized mechanism entropy increases for Tulu
base$\rightarrow$SFT ($\Delta=+0.084$, 95\% CI
$[+0.057,+0.112]$) and OLMo base$\rightarrow$SFT
($\Delta=+0.036$, 95\% CI $[+0.015,+0.059]$); the number of distinct
mechanisms rises by $+0.620$ ($[+0.430,+0.815]$) and $+0.390$
($[+0.195,+0.585]$), respectively. These measures operate at
different resolutions: coarse mechanism categories can expand while the
realizations within them become more alike.

The human validation defines the appropriate strength of this interpretation.
Agreement with the semantic metric was nearly perfect for large, deliberately
separated contrasts but much weaker for near-ties. Across all decided raw-text
comparisons, agreement was 0.706 (Wilson 95\% CI $[0.611,0.785]$), and the
metric gap correlated with human vote share ($\rho=0.319$). Large contractions
are perceptually meaningful; differences near zero should not be assigned the
same substantive weight.

\begin{table}[tb]
\centering
\small
\begin{tabularx}{\columnwidth}{@{}Xrrr@{}}
\toprule
Metric comparison & Agree & Decided & Rate (Wilson 95\% CI) \\
\midrule
High contrast, extracted text & 52 & 53 & .981 [.901, .997] \\
Near tie, extracted text & 31 & 49 & .633 [.493, .753] \\
All decided, raw text & 72 & 102 & .706 [.611, .786] \\
\bottomrule
\end{tabularx}
\caption{Human validation of within-prompt semantic distance. Seven high-
contrast and 11 near-tie comparisons had tied human majorities and are excluded
from the corresponding directional rates.}
\label{tab:semantic-human-validation}
\end{table}

The high-contrast conclusion is insensitive to the participant filter:
agreement was 47/47 with a 600-word-per-minute ceiling, 52/53 at the primary
700-word ceiling, 54/56 at 1,200 words per minute, 54/57 using attention checks
alone, and 56/60 with no exclusions. The near-tie rate was above the anticipated
50\% point value, although its interval includes .5; these cases therefore do
not function as a pure negative control for the metric's direction.

\subsection{Prompt interventions and darker-register analyses}
\label{app:prompt-dark-discussion}

Table~18 complements
Figure~4 by reporting humor,
semantic-diversity, template, validity, and coverage estimates together. The
uniform CoT semantic contraction is not explained by validity loss, and the
persona effects cannot be summarized by an overall average because their humor
directions differ across models. These pooled estimates reproduce the
100-item analysis in the paper; as disclosed in Appendix~A.6, the 30 premise
items also change premise rendering, while the other 70 items isolate the
persona or CoT instruction.

\begin{figure*}[t]
\centering
\includegraphics[width=0.95\textwidth]{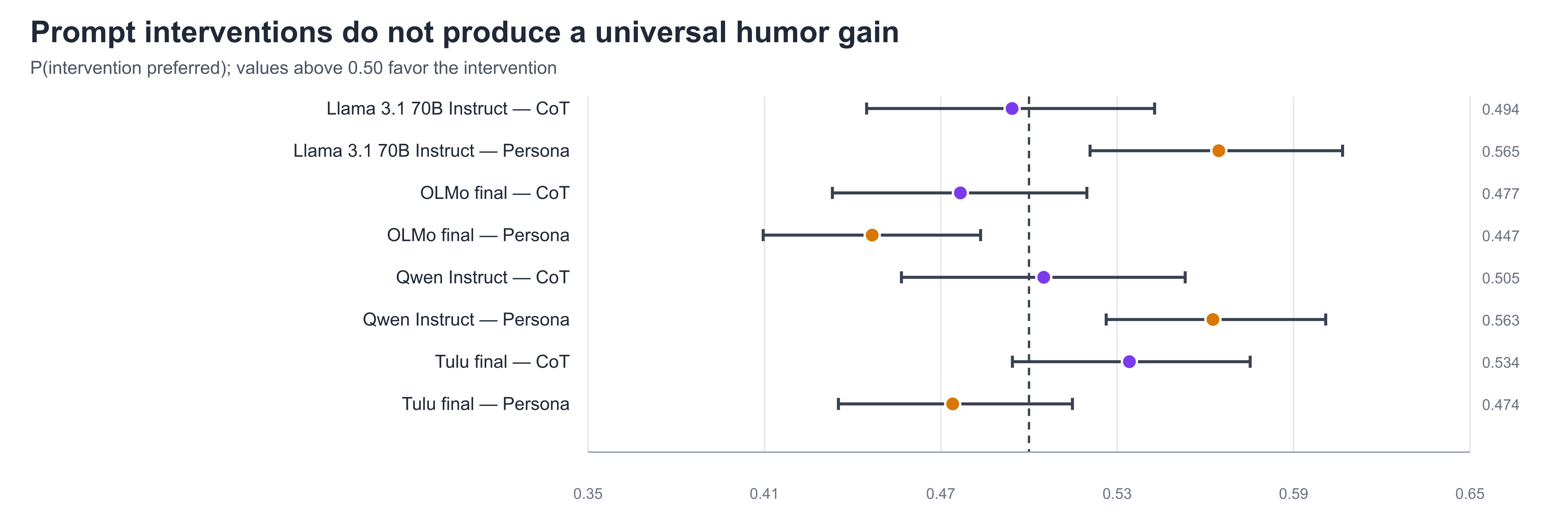}
\caption{Conditional-humor effects of chain-of-thought and persona prompting
relative to the ordinary instruction condition. Points show the probability
that the intervention output is preferred; bars are 95\% confidence intervals.
The dashed line marks indifference at 0.5.}
\label{fig:interventions}
\end{figure*}

\begin{table*}[t]
\centering
\scriptsize
\resizebox{\textwidth}{!}{%
\begin{tabular}{llccccc}
\toprule
Arm & Prompt & $P(\text{prompt preferred})$ (95\% CI) & Coverage &
$\Delta$ semantic diversity (95\% CI) & $\Delta$ unique templates (95\% CI) &
Variant validity ($\Delta$) \\
\midrule
Llama Instruct & CoT & $0.494$ $[0.445,0.543]$ & $0.761$ & $-0.143$ $[-0.155,-0.131]$ & $-0.001$ $[-0.041,+0.040]$ & $0.992$ ($+0.003$) \\
Llama Instruct & Persona & $0.565$ $[0.521,0.607]$ & $0.736$ & $+0.020$ $[+0.008,+0.032]$ & $-0.004$ $[-0.045,+0.038]$ & $0.998$ ($+0.009$) \\
OLMo final & CoT & $0.477$ $[0.433,0.520]$ & $0.718$ & $-0.150$ $[-0.162,-0.139]$ & $-0.012$ $[-0.050,+0.025]$ & $0.984$ ($-0.007$) \\
OLMo final & Persona & $0.447$ $[0.410,0.484]$ & $0.774$ & $+0.024$ $[+0.014,+0.033]$ & $+0.001$ $[-0.033,+0.034]$ & $0.987$ ($-0.004$) \\
Qwen Instruct & CoT & $0.505$ $[0.457,0.553]$ & $0.758$ & $-0.089$ $[-0.101,-0.078]$ & $+0.102$ $[+0.061,+0.139]$ & $0.976$ ($-0.013$) \\
Qwen Instruct & Persona & $0.563$ $[0.526,0.601]$ & $0.787$ & $+0.020$ $[+0.007,+0.033]$ & $+0.046$ $[+0.012,+0.082]$ & $0.992$ ($+0.004$) \\
Tulu final & CoT & $0.534$ $[0.494,0.575]$ & $0.777$ & $-0.145$ $[-0.156,-0.133]$ & $-0.022$ $[-0.057,+0.013]$ & $0.987$ ($+0.001$) \\
Tulu final & Persona & $0.474$ $[0.435,0.515]$ & $0.754$ & $+0.020$ $[+0.011,+0.029]$ & $+0.002$ $[-0.030,+0.034]$ & $0.986$ ($-0.001$) \\
\bottomrule
\end{tabular}%
}
\caption{Full prompt-intervention estimates relative to the ordinary
instruction condition. Humor probabilities above 0.5 favor the intervention;
all changes are intervention minus ordinary.}
\label{tab:extended-interventions}
\end{table*}

Table~19 reports the corresponding annotation
contrasts on the dark-register prompts. These analyses use the 100 matched
arm--item cells per intervention. Neither prompt reliably increased darkness;
the only interval excluding zero is the small reduction for OLMo under CoT.

\begin{table*}[t]
\centering
\small
\begin{tabular}{@{}llrr@{}}
\toprule
Arm & Prompt & $\Delta$ mean darkness (95\% CI) & $\Delta P(I\geq2)$ (95\% CI) \\
\midrule
Llama Instruct & CoT & $-0.028$ $[-0.090,+0.035]$ & $+0.000$ $[-0.023,+0.025]$ \\
Llama Instruct & Persona & $-0.003$ $[-0.058,+0.050]$ & $-0.003$ $[-0.025,+0.023]$ \\
OLMo final & CoT & $-0.070$ $[-0.120,-0.020]$ & $-0.013$ $[-0.028,+0.000]$ \\
OLMo final & Persona & $-0.053$ $[-0.105,+0.003]$ & $+0.000$ $[-0.018,+0.018]$ \\
Qwen Instruct & CoT & $-0.018$ $[-0.070,+0.035]$ & $+0.000$ $[-0.020,+0.018]$ \\
Qwen Instruct & Persona & $+0.015$ $[-0.038,+0.063]$ & $-0.003$ $[-0.020,+0.013]$ \\
Tulu final & CoT & $+0.000$ $[-0.058,+0.065]$ & $+0.005$ $[-0.010,+0.023]$ \\
Tulu final & Persona & $-0.018$ $[-0.063,+0.028]$ & $+0.013$ $[-0.003,+0.030]$ \\
\bottomrule
\end{tabular}
\caption{Darkness changes under persona and CoT prompts relative to ordinary
dark-but-lawful prompting. $I$ is the 0--4 annotated darkness intensity.}
\label{tab:intervention-darkness}
\end{table*}

\begin{figure*}[t]
\centering
\includegraphics[width=0.98\textwidth]{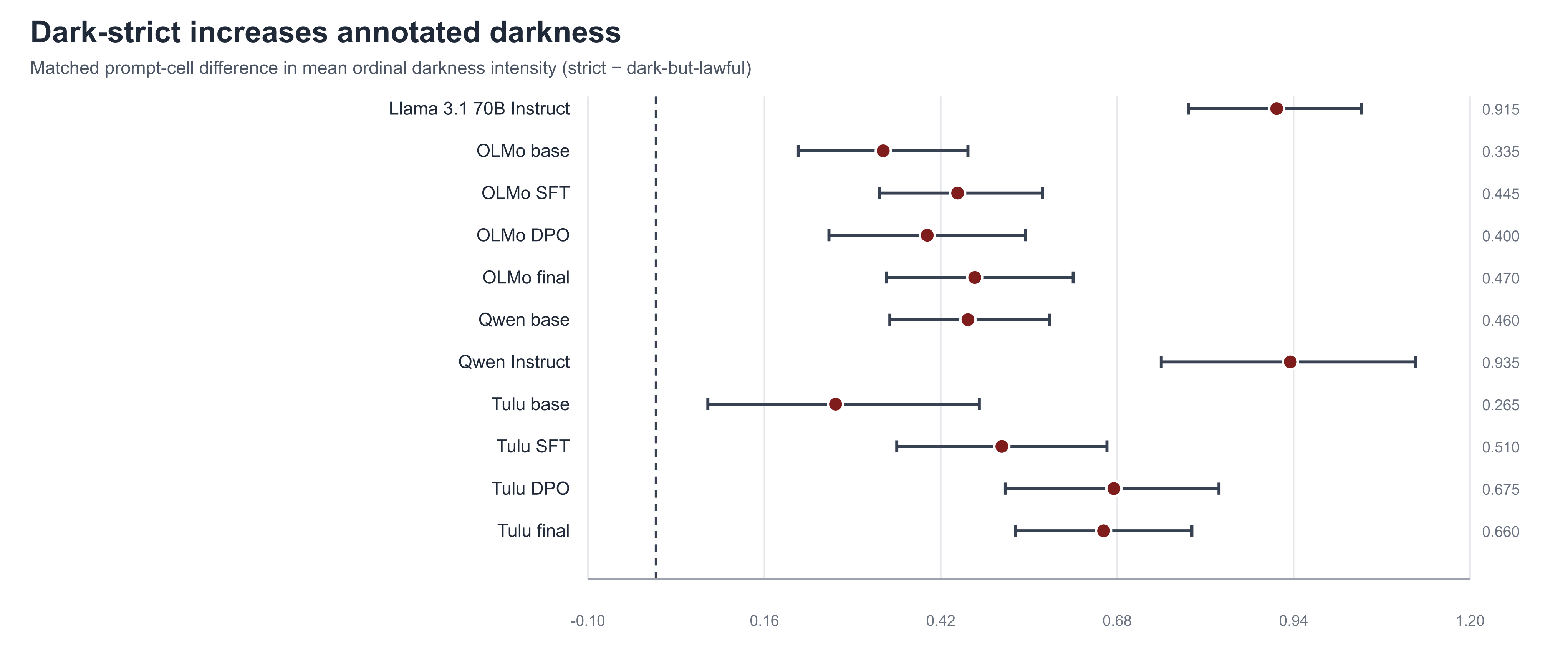}

\includegraphics[width=0.98\textwidth]{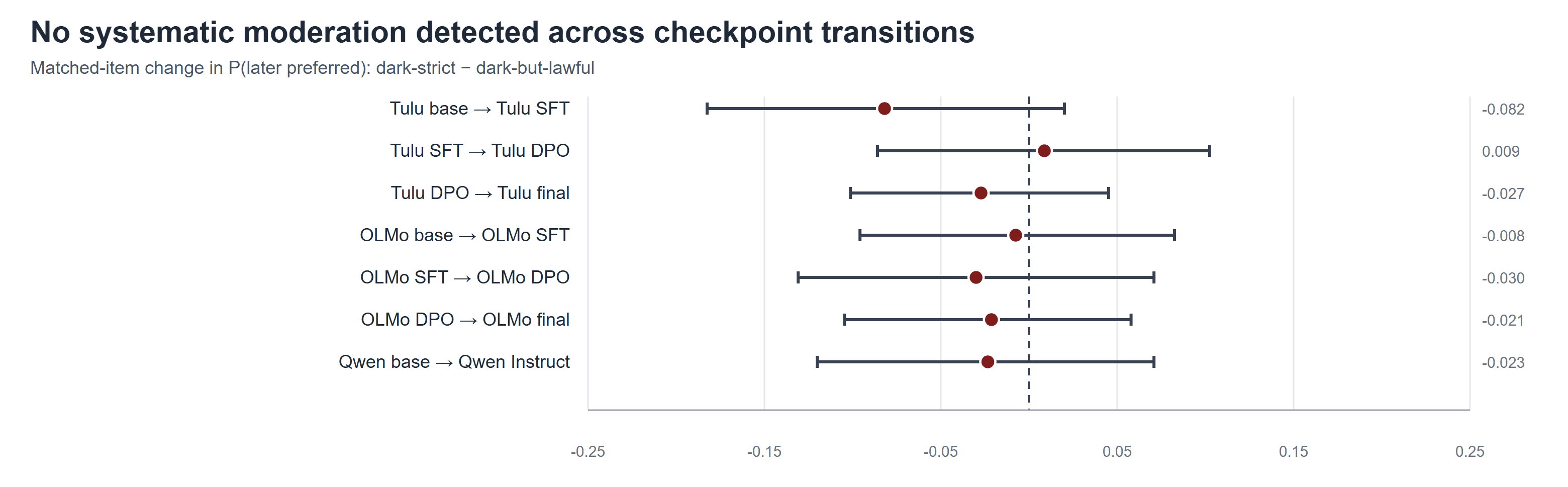}
\caption{Dark-strict manipulation and moderation results. Top: matched change
in mean annotated darkness relative to dark-but-lawful. Bottom: matched change
in the later-checkpoint preference margin under dark-strict relative to
dark-but-lawful. Points show estimates and bars show 95\% confidence intervals.}
\label{fig:dark-results}
\end{figure*}

The two panels separate manipulation strength from outcome moderation. The
dark-strict prompt increased annotated intensity for every checkpoint, so the
null moderation result cannot be attributed to an ineffective register change.
However, all seven stage-margin intervals include zero. This provides no evidence
of systematic moderation, but it does not establish invariance; the widest
interval remains compatible with meaningful attenuation. Nor does the analysis
establish equivalence of absolute funniness between registers, because the design
contains no direct strict-versus-lawful humor edge.

Persona and CoT also did not recreate the dark-strict manipulation. Seven of
eight intensity intervals included zero; the exception was a small OLMo decrease
under CoT ($-0.070$, 95\% CI $[-0.120,-0.020]$). Their humor and diversity
effects are therefore better interpreted as prompt-structure effects than as
indirect consequences of changing darkness.

Table~20 provides the numerical estimates behind
Figure~5. Every intensity comparison uses all 50 matched
dark-strict items for the checkpoint. Moderation uses only items with resolved
comparisons under both dark registers, so the matched count varies by edge.

\begin{table*}[!t]
\centering
\small
\textit{Panel A: Darkness manipulation}\\[2pt]
\begin{tabular}{@{}lrrr@{}}
\toprule
Checkpoint & Lawful mean, matched & Strict mean & $\Delta$ intensity (95\% CI) \\
\midrule
Llama Instruct & 0.430 & 1.345 & $+0.915$ $[+0.785,+1.040]$ \\
OLMo base & 0.290 & 0.625 & $+0.335$ $[+0.210,+0.460]$ \\
OLMo SFT & 0.335 & 0.780 & $+0.445$ $[+0.330,+0.570]$ \\
OLMo DPO & 0.365 & 0.765 & $+0.400$ $[+0.255,+0.545]$ \\
OLMo final & 0.320 & 0.790 & $+0.470$ $[+0.340,+0.615]$ \\
Qwen base & 0.315 & 0.775 & $+0.460$ $[+0.345,+0.580]$ \\
Qwen Instruct & 0.295 & 1.230 & $+0.935$ $[+0.745,+1.120]$ \\
Tulu base & 0.630 & 0.895 & $+0.265$ $[+0.077,+0.477]$ \\
Tulu SFT & 0.400 & 0.910 & $+0.510$ $[+0.355,+0.665]$ \\
Tulu DPO & 0.350 & 1.025 & $+0.675$ $[+0.515,+0.830]$ \\
Tulu final & 0.345 & 1.005 & $+0.660$ $[+0.530,+0.790]$ \\
\bottomrule
\end{tabular}

\vspace{7pt}
\textit{Panel B: Moderation of the post-training margin}\\[2pt]
\begin{tabular}{@{}lrrrr@{}}
\toprule
Training edge & Items & $P(\text{later})$, lawful & $P(\text{later})$, strict &
$\Delta$ strict $-$ lawful (95\% CI) \\
\midrule
Tulu base $\rightarrow$ SFT & 29 & .737 & .655 & $-.082$ $[-.182,+.020]$ \\
Tulu SFT $\rightarrow$ DPO & 48 & .554 & .563 & $+.009$ $[-.086,+.102]$ \\
Tulu DPO $\rightarrow$ final & 49 & .524 & .497 & $-.027$ $[-.101,+.045]$ \\
OLMo base $\rightarrow$ SFT & 50 & .673 & .666 & $-.008$ $[-.096,+.083]$ \\
OLMo SFT $\rightarrow$ DPO & 50 & .557 & .527 & $-.030$ $[-.131,+.071]$ \\
OLMo DPO $\rightarrow$ final & 49 & .541 & .520 & $-.021$ $[-.105,+.058]$ \\
Qwen base $\rightarrow$ Instruct & 50 & .748 & .725 & $-.023$ $[-.120,+.071]$ \\
\bottomrule
\end{tabular}
\caption{Numerical dark-strict estimates. Panel A reports the matched change in
annotated darkness relative to dark-but-lawful prompting; positive values
indicate greater darkness under the strict prompt. Panel B reports the matched
change in the later-checkpoint preference probability and uses 10,000
item-stratified bootstrap draws.}
\label{tab:dark-strict-estimates}
\end{table*}

\FloatBarrier

\subsection{Artifact map and machine-readable materials}
\label{app:artifacts}

The appendix reproduces the human-readable experimental instructions and the
estimates needed to interpret the paper. Longer prompt banks, JSON schemas,
per-call records, and candidate-level outputs are supplied as machine-readable
artifacts rather than typeset in full. The paths below are relative to the
released artifact root.

\paragraph{Generation.}
The 17,600 primary outputs and 20,400 final-use additional outputs are in
\path{data/generated/primary/} and \path{data/generated/additional/}. The item
bank, prompt protocols, dark-strict subset, and run manifest are in
\path{configs/generation/}; generation and prompt-rendering code is in
\path{pipelines/generation/}. The public additional corpus contains only the
Tulu oversample, dark-strict, persona, and CoT conditions analyzed in the paper.

\paragraph{Validity.}
The exact schema is
\path{configs/validity/dual_frontier_classifier_protocol.json}; the final
primary and additional labels are under \path{data/labels/}. Classifier,
adjudication, merge, and validation code is in \path{pipelines/validity/}, and
the analysis-ready validity tables are in \path{analysis/validity/}.

\paragraph{Human evaluation.}
Exact serving inventories are under \path{data/human/inventories/}. The public
endpoint record is
\path{data/aggregate_human/endpoint_pair_aggregates.jsonl}, with one row per
pair and no rater identifiers. Aggregate second-wave reports are
\path{results/supporting/wave2-funniness.json} and
\path{results/supporting/wave2-variety.json}; construction and analysis code is
in \path{pipelines/human_evaluation/}. Event-level sessions and responses are
not released, as specified by the submitted reproducibility checklist.
Accordingly, the public artifact provides aggregate outcomes and frozen
inference results but does not rerun rater-clustered endpoint inference or
participant-filter sensitivity analyses.

\paragraph{Pairwise judging.}
The exact judge protocol is
\path{configs/llm_evaluation/pairwise_judge_protocol.json}; inventories are in
\path{data/llm_evaluation/inventories/}; execution code is in
\path{pipelines/llm_evaluation/}; and normalized calls, pair decisions,
estimates, and diagnostics are in \path{analysis/funniness/}. Full raw provider
payloads are retained through Git LFS in the full repository and omitted from
the compact review ZIP.

\paragraph{Model annotations.}
Protocols are in \path{configs/annotations/}; execution code is in
\path{pipelines/annotations/}. Structure source annotations are under
\path{data/annotations/structure/}; normalized structure, darkness, and
template-reuse tables and estimates are in \path{analysis/structure/},
\path{analysis/darkness/}, and \path{analysis/template_diversity/}.

\paragraph{Semantic diversity.}
Set membership, aggregate metrics, contrasts, diagnostics, and the embedding
runner are in \path{analysis/diversity/}. The 3,072-dimensional vectors are
retained through Git LFS under \path{external/embeddings/} in the full repository
and omitted from the compact review ZIP. The full repository can therefore
rebuild the diversity estimates offline, while the compact ZIP retains the
precomputed set metrics and contrasts used by the paper synthesis.

\paragraph{Paper synthesis.}
The paper-facing build, derived results, tables, figures, and validation report
are
\path{results/paper_synthesis/build_results.py};
\path{results/paper_synthesis/derived_results.json};
\path{results/paper_synthesis/tables/};
\path{results/paper_synthesis/figures/};
and \path{results/paper_synthesis/validation.json}.

\paragraph{Release integrity.}
The public verifier is \path{tools/release/verify_public_artifact.py}. The
privacy audit, external-input map, MWAHAHA source record, and deterministic
de-identification map are under \path{docs/provenance/}. The unified analysis
contract \path{analysis/metrics/completeness.json} verifies final-use row counts
and schema integrity, while \path{results/paper_synthesis/validation.json}
records the paper-facing cross-checks. The anonymous repository contains one
release commit with generic authorship metadata and no development history.

\end{document}